%% file: main.tex
\documentclass{article} %
\usepackage{iclr2027_conference,times}

\input{math_commands.tex}

\input{preamble}

\usepackage{hyperref}
\usepackage{url}

\title{STODA: Structured Tiling via Orthogonal Design Adapters}

\author{Harshavardhan Adepu$^{1}$ \quad Vikas Singh$^{1}$}

\iclrfinalcopy
\begin{document}

\maketitle
{\renewcommand{\thefootnote}{1}\footnotetext{University of Wisconsin-Madison}}

\input{sec/abstract}
\input{sec/introduction}
\input{sec/background}

\input{sec/hr_moe_arch}

\input{sec/hr_moe_anal}

\input{sec/experiments2}

\input{sec/related_work}
\input{sec/conclusions}

\bibliography{main}
\bibliographystyle{iclr2027_conference}

\newpage
\appendix
\input{sec/appendix}

\end{document}

%% file: math_commands.tex
\usepackage{amsmath,amsfonts,bm}

\def\eqref#1{equation~\ref{#1}}

\def\1{\bm{1}}

\DeclareMathAlphabet{\mathsfit}{\encodingdefault}{\sfdefault}{m}{sl}
\SetMathAlphabet{\mathsfit}{bold}{\encodingdefault}{\sfdefault}{bx}{n}

%% file: preamble.tex
\usepackage[dvipsnames]{xcolor}

\usepackage{comment} %
\usepackage{dsfont}  %
\usepackage{upgreek} %
\usepackage{mathtools} %
\usepackage{multirow}
 \usepackage{array}

\usepackage{amsthm}

\usepackage{soul}

\newtheorem*{theorem*}{Theorem}
\newtheorem*{lemma*}{Lemma}
\newtheorem{proposition*}{Proposition}

\usepackage{color, colortbl}
\definecolor{LightCyan}{rgb}{0.88,1,1}
\definecolor{Gray}{gray}{0.9}
\definecolor{cgreen}{rgb}{0.38, 0.85, 0.21}

\usepackage{tabularx}
\usepackage{algorithm}
\usepackage{algorithmic}
\usepackage{bm}
\usepackage{paralist}

\usepackage{subcaption}
\usepackage{enumitem}

\usepackage{booktabs}

\usepackage{wrapfig}
\usepackage{makecell}

\theoremstyle{plain}
\newtheorem{theorem}{Theorem}[section]
\newtheorem{proposition}[theorem]{Proposition}

\theoremstyle{definition}

\theoremstyle{remark}

\theoremstyle{definition}
\newtheorem*{remark*}{Remark}

%% file: sec/abstract.tex
\begin{abstract}
Modern foundation models increasingly rely on functional decomposition, representing complex mappings as mixtures of simpler primitives.
Sparse Mixture-of-Experts (MoE) architectures provide an efficient realization of this principle, but often suffer from expert collapse.
Existing load-balancing heuristics encourage statistical uniformity, yet do not enforce functional diversity by construction.
We propose \textbf{STODA}: \textbf{S}tructured \textbf{T}iling via \textbf{O}rthogonal \textbf{D}esign \textbf{A}dapters, a framework that partitions the global mapping space using algebraic structures derived from Orthogonal Designs.
Each expert follows a lightweight \emph{view--core--unview} architecture: a fixed Hurwitz--Radon (HR) view transform, a learnable core module, and an inverse mapping.
The anti-commutativity and skew-symmetry of the HR family provide a tractable algebraic mechanism for expert diversification: at the generator level they yield orthogonal token views and non-degenerate mixing, while for linearized cores they identify collapse conditions and balanced cross-term structure under routed mixtures.
To validate the framework under strict resource constraints, we study STODA in the Parameter-Efficient Fine-Tuning (PEFT) setting for diffusion models.
Empirically, STODA matches or surpasses state-of-the-art methods while requiring dynamic computation and fewer active parameters.
\end{abstract}

%% file: sec/introduction.tex
\section{Introduction}
\label{sec:intro}

Modern foundation models are increasingly built around a simple principle: \emph{scale capacity without scaling compute}.
Sparse Mixture-of-Experts (MoE) architectures exemplify this trend, particularly in large language models \citep{dai2024deepseekmoeultimateexpertspecialization,fedus2022switchtransformersscalingtrillion}.
Their appeal lies in a favorable quality--compute tradeoff: model capacity scales with parameter count, while only a small subset of experts is activated per token \citep{shazeer2017outrageouslylargeneuralnetworks,jiang2024mixtralexperts}.
Although MoEs are most prominent in language models, similar scaling strategies are emerging in diffusion models as well \citep{NEURIPS2023_821655c7,pmlr-v267-cheng25d}.
These results suggest a broader trend: as models grow larger, conditional specialization becomes an increasingly effective scaling mechanism.

\textbf{Is MoE only about a smaller active footprint?}
One motivation for MoE is the reduced active footprint per token.
While true, the deeper principle is {\em functional decomposition}: representing a complex global mapping as a mixture of simpler, specialized mappings, where only a few experts are adaptively activated.
Recent work suggests that such compositions are more than a heuristic, motivating a composition-centric view of MoE in which the model mapping is assembled from a set of specialized experts.
Two recent ideas \citep{NEURIPS2023_29dd9e01,tian2025composing} make this perspective explicit at complementary levels: {\em distributions} and {\em solutions}.
At the {\em distribution level}, \citet{NEURIPS2023_29dd9e01} formulates composition for iterative generative processes.
Composite targets are constructed by combining base distributions through binary composition rules, instantiated via classifier guidance.
At the {\em solution/parameter level}, \citet{tian2025composing} shows that, for Abelian-group reasoning, Fourier modes diagonalize the objective, while a semiring structure enables clean functional composition through parameter composition.
Their insight is that the algebraic structure of the modes prevents {\em interference} during composition.
Together, these works suggest a common principle: {\em when the primitives possess the right structure, composition becomes stable} \citep{NEURIPS2023_29dd9e01,tian2025composing}.

\textbf{What does composition mean for diffusion models?}
In MoE architectures, experts act as functional primitives that {\em tile} the token representation space.
Each expert models a subset of the global transformation, while the router learns how to select and combine them \citep{jacobs_amole,NEURIPS2022_91edff07}.
This perspective extends naturally to fine-tuning, where training from scratch is prohibitively expensive.
So, we replace the standard monolithic adapter with an MoE adapter, using token heterogeneity in diffusion models to induce expert specialization.
Ideally, each expert captures a distinct transformation regime, and routing becomes a learned lookup over the expert library.

\begin{wrapfigure}{r}{0.4\textwidth}
    \vspace{-10pt}
    \centering
\includegraphics[width=\linewidth]{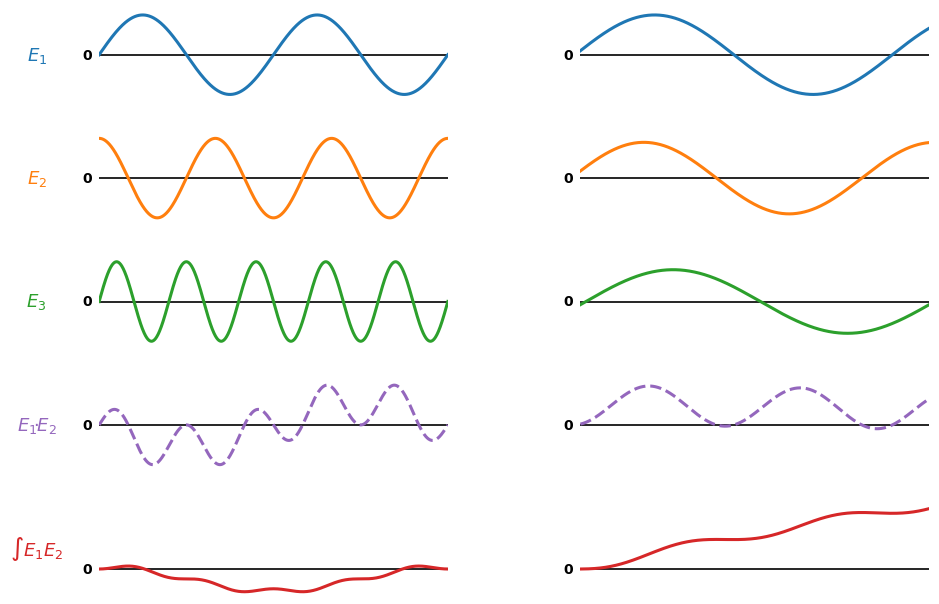}
    \vspace{-17pt}
    \caption{\footnotesize  Each panel shows three experts and their sum. The cross-term row measures pointwise correlation between experts. The cumulative integral row measures accumulation. \textbf{(a)} Orthogonal experts: the cross-term oscillates symmetrically (integral bounded near zero). \textbf{(b)} Correlated experts: the cross-term stays positive, integral grows.}
    \label{fig:correlated-experts}
    \vspace{-15pt}
\end{wrapfigure}
\textbf{Modularity in adapters for diffusion?}
Training MoE modules can lead to \emph{expert imbalance} or collapse, where routers overuse a subset of experts.
This motivates load-balancing/routing heuristics \citep{lepikhin2021gshard,fedus2022switchtransformersscalingtrillion,zoph2022stmoedesigningstabletransferable}.
However, balanced usage does not guarantee {\em functional diversity}: experts may still learn redundant mappings.
Thus, the desired ``tiling'' of the representation space remains incomplete.
The composition perspective suggests an alternative: structure experts so their mixtures have controlled cross-terms (Fig.~\ref{fig:correlated-experts}).
We try to realize this idea geometrically.

\textbf{What properties would good tiles have?}
Roughly, we seek expert views that are:
\begin{inparaenum}[(i)]
\item {\em compute efficient}, so routing incurs minimal overhead,
\item {\em maximally distinct} across experts, to discourage collapse,
\item {\em stable under mixing}, so expert combinations remain well-behaved, and
\item {\em principled in scale}, so the number of non-redundant experts is theoretically grounded.
\end{inparaenum}
Satisfying all four properties simultaneously is nontrivial.
In particular, property (iii) is subtle: diversity alone is easy, but {\em composable diversity} needs mixtures of experts to behave predictably without introducing uncontrolled cross-terms or degeneracies.
Put differently, we seek diverse expert views that remain well-conditioned.

\begin{wrapfigure}{r}{0.3\textwidth}
    \vspace{-15pt}
    \centering
    \includegraphics[width=\linewidth]{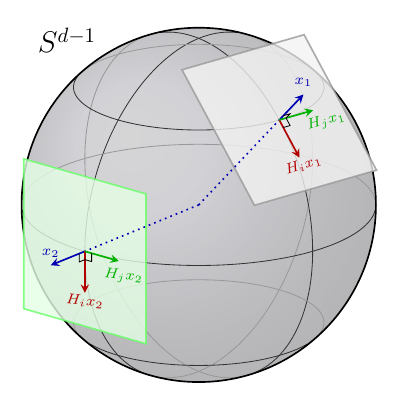}
    \vspace{-30pt}
 \caption{\footnotesize Tangential directions generated by HR matrices on the unit sphere.
Although non-trivial HR families exist only in even dimensions (and $S^2$ admits no nowhere-vanishing vector fields), we use the 3D sphere only for intuition; our construction operates in high-dimensional latent spaces.}
    \label{fig:HR-demonstration}
    \vspace{-5mm}
\end{wrapfigure}
\textbf{This work: STODA.}
We start with orthogonal designs \citep{Seberry2017}, particularly the Hurwitz--Radon (HR) family.
An HR family consists of skew-symmetric orthogonal matrices that pairwise anti-commute \citep{Shapiro+2000}.
In STODA, each expert follows a {\em view--core--unview} structure: a fixed HR view transform, a lightweight learnable core, and an inverse mapping.
Its structure constrains the conjugation of the core, giving expert distinctness and mixing stability.
We show that these properties help isolate a structural bias in~\S\ref{sec:analysis} .
Our contributions are:
\begin{inparaenum}[(a)]
\item We propose STODA, a compositional PEFT framework for diffusion models that promotes principled expert diversity through orthogonal transforms from the HR family.
\item We show that the HR-based view--core--unview structure provides structural resistance to expert collapse. We further analyze routed mixtures: for top-$k$ routing with $k\ge 2$, HR anti-commutativity yields balanced cross-term structure among active routed experts.
\item We evaluate STODA on standard benchmarks and demonstrate competitive performance against established PEFT methods with a favorable parameter--compute tradeoff.
\end{inparaenum}
Of independent interest is the analogy to \citet{tian2025composing}: just as Fourier modes diagonalize objectives in Abelian-group reasoning, HR views diagonalize the expert input space.
Both approaches use algebraic structure to suppress interference under composition: parameter space in \citet{tian2025composing} and function space in STODA.

%% file: sec/background.tex
\section{Preliminaries}
\label{sec:preliminaries}
\textbf{Mixture-of-Experts.}
An MoE layer replaces a dense layer with experts $\{E_i\}_{i=1}^N$ and a router that routes the tokens to these experts:
\begin{equation*}
\mathrm{MoE}(x) = \sum_{i=1}^{N} g_i(x)\,E_i(x) \quad \text{ ~s.t.~ } \quad g_i(x)\ge 0, \quad \sum_i g_i(x)=1, 
\end{equation*}
In sparse MoE, only the top-$k$ weights are nonzero for each token. We view MoE as {\em conditional composition}: the router picks a subset of experts whose outputs combine into a final update.

\textbf{Expert Collapse.}
A key challenge across these architectures is expert collapse, where the router
converges to favoring a few experts 
\citep{shazeer2017outrageouslylargeneuralnetworks}, and adapters converge to redundant
updates \citep{zou2026flylora}.
Existing MoE-PEFT methods counter this with auxiliary load-balancing losses that enforce
uniform utilization \citep{li2024mixloraenhancinglargelanguage,
zadouri2023pushingmixtureexpertslimit, shazeer2017outrageouslylargeneuralnetworks}, or with
frozen random projections that decorrelate experts \emph{in expectation}
\citep{zou2026flylora}.
STODA asks instead for distinctness that holds exactly, for every token and before any gradient step. This requires a family of transforms that are mutually orthogonal by construction rather than on average.

\textbf{Hurwitz--Radon (HR) families.}
A (real) orthogonal design is a matrix $R \in\mathbb{R}^{n\times n}$ whose entries are drawn from $\{0,\pm x_1,\dots,\pm x_u\}$. It satisfies the identity
$R(x)^\top R(x) \;=\; \Big(\sum_{\ell=1}^{u} x_\ell^2\Big)\,I_n$.
An HR family is a special class of Orthogonal Designs, defined as
a set $\{H_1,\dots,H_s\} \in \mathbb{R}^{n\times n}$ where
\begin{equation}
H_i^\top H_i = I,\quad H_i^\top=-H_i, \quad
H_iH_j=-H_jH_i\ \ (i\neq j).
\label{eq:HR_def}
\end{equation}

\begin{wrapfigure}{r}{0.45\textwidth}
    \vspace{-25pt}
    \centering
    \includegraphics[width=\linewidth]{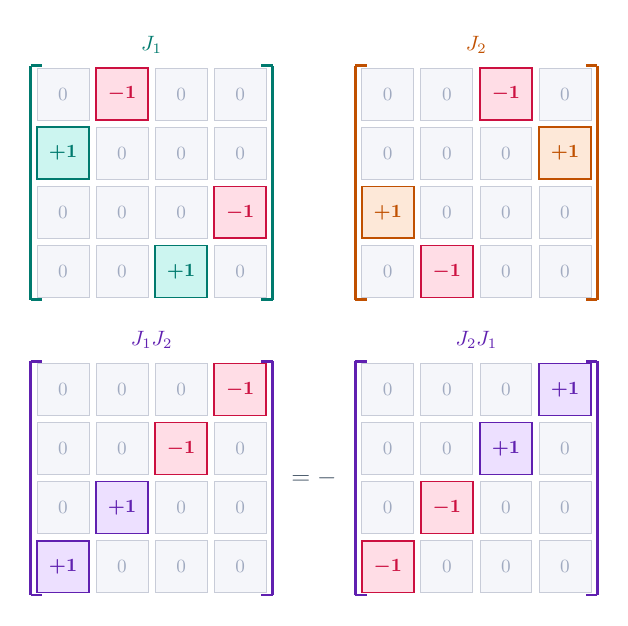}
    \vspace{-22pt}
    \caption{\footnotesize Anti-commutative property of two HR matrices in $\mathbb{R}^4$. Anti-commutativity implies orthogonal/maximally distant transformations.}
    \label{fig:anti-commutativity}
    \vspace{-20pt}
\end{wrapfigure}

Each condition in (\ref{eq:HR_def}) buys a property STODA needs. Orthogonality makes every
view norm-preserving; skew-symmetry makes it \emph{tangential}, $\langle H_ix, x\rangle = 0$;
and anti-commutativity makes views from different generators mutually orthogonal,
$\langle H_ix, H_jx\rangle = 0$ for every $x$ and every $i\neq j$
(Fig.~\ref{fig:anti-commutativity}). On $S^{n-1}$ the family therefore traces $s$
everywhere-orthonormal tangent directions (Fig.~\ref{fig:HR-demonstration}). The same cancellation extends to mixtures:
any $M(\alpha)=\alpha_0 I+\sum_i\alpha_i H_i$ is isometric up to scale
\citep{germaitahr1974, LAM199369}, so combining views cannot degenerate.

Two practical consequences come out. The number of generators available in dimension $n$ is
$\rho(n)-1$, where $\rho(n)$ is the Radon--Hurwitz number \citep{germaitahr1974, LAM199369}.
This provides a principled ceiling on how many non-redundant experts a layer can host. And they are cheap:
HR matrices are built recursively from $2\times2$ primitives by Kronecker products with
entries in $\{0,\pm1\}$, so applying $H_i$ is a sequence of sign flips and permutations, not
a dense product. STODA uses each $H_i$ as a fixed \emph{view generator}
$V_i(x)=H_ix$ and lets each expert learn \emph{within} its own view.

%% file: sec/hr_moe_arch.tex
\section{STODA: Setting up the Architecture}
\label{sec:architecture}

\begin{figure}[tb!]
    \centering
    \resizebox{.75\linewidth}{!}{%
        \includegraphics[height=100pt]{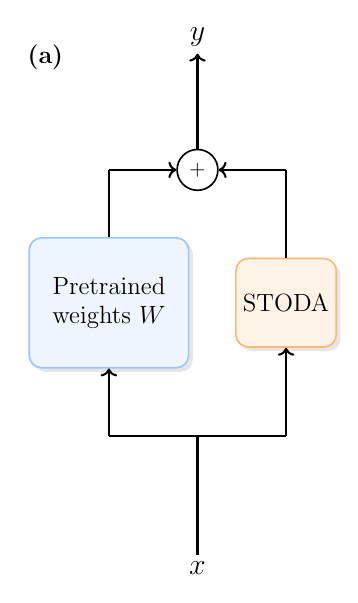}%
        \hspace{0.1cm}%
        \includegraphics[height=100pt]{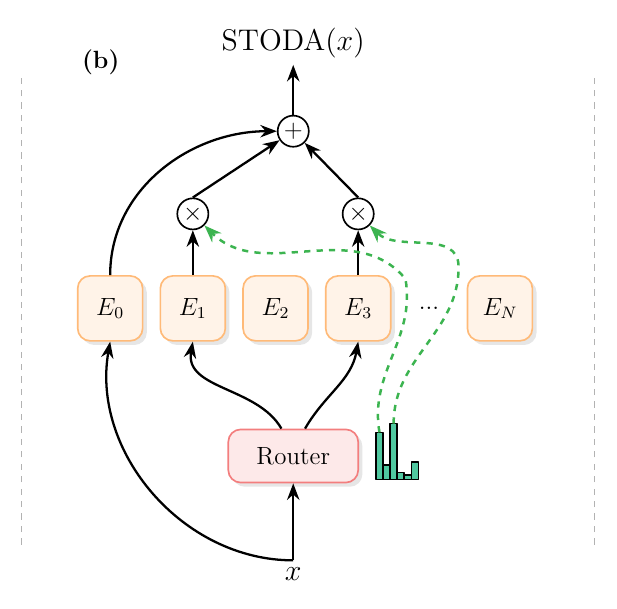}%
        \hspace{0.1cm}%
        \includegraphics[height=100pt]{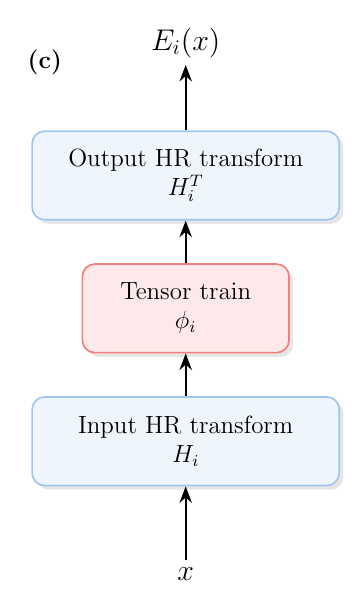}%
        \vspace{-5pt}
    }
    \vspace{-10pt}
    \includegraphics[height=24pt]{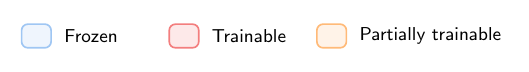}
    \vspace{-5pt}
    \caption{\footnotesize \textbf{(a)} Addition of STODA module parallel to the pretrained weights $W$. \textbf{(b)} STODA architecture: shared expert is always selected while the router activates the remaining experts per token. The routed experts are weighted by the gate scores before combining. \textbf{(c)} Expert architecture: the input undergoes an HR transformation followed by the tensor train function and then an inverse HR transformation.}
    \label{fig:stoda architecture}
    \vspace{-4mm}
\end{figure}

STODA gives each routed expert a \emph{structured view} of the token, chosen so that 
\begin{inparaenum}[\bfseries (i)]
\item different experts see different views and \item these views are well-behaved under router mixing.
\end{inparaenum}
These two properties (diversity$+$composability) are not independent: in \S\ref{sec:Theoretical Analysis of STODA Experts}, we will see that the algebraic structure of HR family gives both via the {\em conjugation} of each expert's learnable core by its view transform.

Let $W\in\mathbb{R}^{d\times d}$ be a frozen pretrained linear map in a diffusion model and let $x\in\mathbb{R}^d$ be the input token.
STODA is inserted simply as an additive residual module:
\begin{equation}
    y = Wx + \text{STODA}(x).
\end{equation}
This preserves the pretrained setup while allowing task-specific adaptation through a lightweight routed module (Fig.~\ref{fig:stoda architecture}a).
Following \citep{dai2024deepseekmoeultimateexpertspecialization, yang2024qwen2technicalreport},
we use a shared expert $E_0$ that processes all tokens and a pool of $N$ routed experts $\{E_i\}_{i=1}^N$.
The overall output is
\begin{equation}
    \text{STODA}(x) = E_0(x) + \sum_{i \in \mathcal{S}} g_i(x)\,E_i(x), \qquad \text{where}\: \mathcal{S} = \textsc{TopK}(\hat{g}, k)
    \label{eq:stoda_mixture}
\end{equation}
where $g_i(x)\ge 0$ are router weights with sparse top-$k$ support, $\hat{g}(x)$ are the router logits. 
$E_0$ anchors the update in the pretrained coordinate frame, while routed experts provide token-dependent specialization (Fig.~\ref{fig:stoda architecture}b).
Unlike standard MoEs, where $N$ is arbitrary, the Radon-Hurwitz number bounds STODA's maximum number of functionally diverse experts ($\rho(d)-1$). 

\subsection{The View--Core--Unview Experts}
\label{sec:expert_design}

One way to prevent expert collapse is to ensure that experts see different inputs.
In STODA, each expert applies a fixed HR view transform $H_i$, a lightweight core $\phi_i$, and then maps back with $H_i^\top$:
\begin{equation}
    E_i(x) = H_i^\top \,\phi_i(H_i x).
    \label{eq:expert_eqn}
\end{equation}
We parameterize $\phi_i$ with Tensor Trains to achieve high expressivity with low parameter cost and enable cross-core information flow.
Importantly, $H_i$ is {\em not} the expert itself, but a generator of orthogonal views, and $\phi_i$ is the learnable function defined on that view (Fig.~\ref{fig:stoda architecture}c).

\textbf{Compute benefits.} Dense random orthogonal rotations cost $\mathcal{O}(d^2)$ per token, which is not ideal. For HR matrices, due to the recursive Kronecker constructions with entries in $\{0,\pm1\}$, we get multiply-free operations and fast application in $\mathcal{O}(d\log d)$ time--- essentially ``free'' (relative to adapter core compute).

\paragraph{Tiling behavior.}
The router adds expert outputs, so composition in an MoE is literally addition in function
space. 
The interesting question is
\emph{not} whether experts can be added, but 
what structure on the expert family makes this sum behave (at least in an idealized case) like a ``union of tiles'' instead of interference?
To check this, let us unpack the expert form.
Writing $V_i(x)=H_i x$ and $U_i(z)=H_i^\top z$, we express each expert as
$E_i \;=\; U_i \circ \phi_i \circ V_i$,
The router mixes a structured family of \emph{conjugated cores} (these cores are not unrelated functions):
\begin{equation}
F(x)\;=\;\sum_{i\in\mathcal{S}(x)} g_i(x)\,H_i^\top\,\phi_i(H_i x).
\end{equation}
In a generic MoE, nothing prevents experts from learning redundant functions even under this addition.
In STODA, due to the view--core--unview structure, we get a structural non-interference bias: the conjugation $H_i^\top(\cdot)\,H_i$ constrains both what the learned core can be for collapse to occur and how expert outputs interact under mixing (discussed in \S\ref{sec:Theoretical Analysis of STODA Experts}).

\subsection{The Shared Expert (the anchor) and the Router}
\label{sec:shared_expert}
In fine-tuning, the backbone has learned a useful coordinate frame.
So, the shared expert can operate in the native frame by setting $H_0=I$ in (\ref{eq:expert_eqn}).
This gives a stable anchor, while routed experts operate through HR-generated views that are tangential/orthogonal in the sense analyzed in \S\ref{sec:Theoretical Analysis of STODA Experts}. 
In STODA, diversity comes from the view generators $\{H_i\}$, not from routing schemes.
So, to keep routing lightweight, we use a linear router $G(x)=W_g x$ with $W_g\in\mathbb{R}^{N\times d}$, select the top-$k$ logits for each token, and apply a softmax over the selected set to obtain sparse weights $\{g_i(x)\}$, see
Alg.~\ref{alg:full adapter algo}.

%% file: sec/hr_moe_anal.tex
\section{Composable Diversity: Why the Experts Mix Stably}
\label{sec:Theoretical Analysis of STODA Experts}
\label{sec:analysis}

We now formalize what the structure in ({\ref{eq:expert_eqn}}) buys us: first, that the HR views themselves are diverse and mix without rank collapse (\S\ref{sec:gen_mixing}). Then, we see that the conjugation of the learned core by the view provides structural resistance to expert collapse and controls cross-terms under routing (\S\ref{sec:expert_guarantees}).

\subsection{View geometry and generator-level mixing}
\label{sec:gen_mixing}

We first notice that different HR generators send each token to orthogonal views.

\begin{proposition}[Orthogonal tangent frame]
\label{prop:orthogonal_views}
Let $\{H_1,\ldots,H_s\}$ be an HR family in $\mathbb{R}^d$. For any $x\in\mathbb{R}^d$:
\begin{inparaenum}[(i)]
\item $\langle H_i x,\, x\rangle = 0$ for all $i$,
\item $\langle H_i x,\, H_j x\rangle = 0$ for all $i\neq j$,
\item $\|H_i x\| = \|x\|$ for all $i$.
\end{inparaenum}
Therefore, $\{x,\, H_1 x,\,\ldots,\, H_s x\}$ is a set of $s{+}1$ pairwise orthogonal vectors, each of norm $\|x\|$.
\end{proposition}

On the unit sphere $S^{d-1}$, each $H_i$ defines a smooth, nowhere-vanishing tangent vector field $x\mapsto H_i x$. The HR family gives $s$ such fields that are everywhere orthonormal. 
From \citet{55675aeb-4809-3216-ae2c-70fd3e52ec7f}, we know that the maximum number of linearly independent continuous tangent vector fields on $S^{d-1}$ is exactly $\rho(d)-1$, where $\rho(d)$ is the Radon--Hurwitz number.
The HR family achieves this bound, so $\rho(d)-1$ is the maximum number of  distinct view generators for the geometry. 
Prop.~\ref{prop:orthogonal_views} tells us that expert \emph{inputs} are diverse.
Next, we see that \emph{mixing} these views does not introduce degeneracy.

\begin{proposition}[Mixing of HR generators]
\label{prop:hr_mixing}
Let $\{H_1,\ldots,H_N\}$ be an HR family in $\mathbb{R}^d$ and $\alpha_0,\ldots,\alpha_N\in\mathbb{R}$.
Let \(M=\alpha_0 I+\sum_{i=1}^{N}\alpha_i H_i\).
Then
$M^\top M=\Big(\sum_{i=0}^{N}\alpha_i^2\Big) I .$
\end{proposition}

\noindent So any linear combination of HR generators is full-rank and isometric up to a scalar factor.
This is the ``mixing is well-conditioned'' statement for view-generators.
These two results (orthogonal inputs and non-degenerate mixing) hold for the \emph{views} alone.
We now turn to the \emph{expert functions} $E_i = H_i^\top \phi_i(H_i\,\cdot\,)$, where the learned core $\phi_i$ enters through conjugation.

\subsection{Expert-level behavior}
\label{sec:expert_guarantees}

\textbf{Structural resistance to expert collapse.}
Prop.~\ref{prop:orthogonal_views}--\ref{prop:hr_mixing} do not say anything about the learned cores.
Our next result shows that the conjugation $H_i^\top(\cdot)\,H_i$ severely constrains \emph{which} cores can lead to expert collapse.
All proofs are in supplement.

\begin{theorem}[Anti-collapse]
\label{thm:anti_collapse}
Let $\{H_1,\ldots,H_s\}$ be an HR family in $\mathbb{R}^d$. Set $H_0=I$ for shared expert. Consider experts with a shared linear core $A\in\mathbb{R}^{d\times d}$:
\begin{equation}
E_i(x) = H_i^\top A\, H_i\, x, \qquad i=0,1,\ldots,s.
\label{eq:linear_expert}
\end{equation}
Then $E_i = E_j$ for all $i,j\in\{0,\ldots,s\}$ if and only if $A$ lies in the commutant of the algebra generated by $\{H_1,\ldots,H_s\}$.
This commutant has real dimension at most $(d/d_{\mathrm{irr}})^2 \cdot \dim_{\mathbb{R}}(D)$, where $d_{\mathrm{irr}}$ is the dimension of the irreducible representation of the Clifford algebra $\mathrm{Cl}(0,s)$ generated by the $H_i$ and $D\in\{\mathbb{R},\mathbb{C},\mathbb{H}\}$ is its Schur division algebra 
($\dim_{\mathbb{R}}(D) \leq 4$).
\end{theorem}

\textbf{Will random orthogonal views not work?}
For generic orthogonal matrices $\{Q_1,\ldots,Q_s\}$, the  collapse condition needs $A$ to commute with all products $Q_j Q_i^\top$. These products are generic rotations whose commutant structure depends on their specific eigenspace decomposition.
We do not know how to bound this commutant: it can be large if the $Q_i$ share eigenstructure. But the HR family  gives a dimension-independent bound ($\dim_{\mathbb{R}}(D)/d_{\mathrm{irr}}^2$ depends only on $s$, not on~$d$).

\textbf{Tensor-train cores and independently learned experts.}
In our fine-tuning experiments, each core is a two-factor tensor train $A_i=\sum_{r=1}^{2} B_r^{(i)}\otimes C_r^{(i)}$, which is linear in $x$. Hence, the theorem Thm.~\ref{thm:anti_collapse} can be applied.
The theorem assumes a shared core, which is the worst case for collapse. When the cores are learned independently, expert $j$ can reproduce expert $i$ only if $A_j$ equals the rotated core $R_{ij}A_iR_{ij}^\top$ with $R_{ij}=H_jH_i^\top$. In general, this rotated core is far from any bond-2 tensor train. We discuss this in Prop.~\ref{prop:pairwise_sep}. Specifically, we show that there exists a lower bound $\|E_i-E_j\|_F\ge\rho_{ij}\|E_i\|_F$, which holds for any core that expert $j$ can learn. For a general nonlinear core, such as the MLP experts in our pre-training study (\S\ref{sec: Applying STODA to Diffusion Pre-Training}), the theorem holds only locally. Collapse then requires $H_i^\top J_\phi(H_i x)\,H_i = J_\phi(x)$ for the core Jacobians, and at the origin this condition reduces to the commutant condition.

Apart from collapse, we also need to understand if \emph{mixing} distinct experts preserves conditioning.
\begin{quote}
\emph{\color{blue}When the router forms a token-dependent mixture of expert outputs, what object is being mixed, and where does HR cancellation still matter?}
\end{quote}

The answer is that the HR structure shows up most cleanly in the \emph{local linearization} of the routed module.
Fix a token $x$ and consider the routed adapter (omitting the shared expert for clarity) with 
$\mathcal{S}(x)$ being the top-$k$ expert set:
\begin{equation}
F(x) = \sum_{i\in\mathcal{S}(x)} g_i(x)\,H_i^\top\,\phi_i(H_i x),
\end{equation}
Each expert's Jacobian is a conjugated core Jacobian,
$J_{E_i}(x) \;=\; H_i^\top\,J_{\phi_i}(H_i x)\,H_i.$
This is the {\em same} conjugation structure Thm.~\ref{thm:anti_collapse} uses for collapse, now used in mixing.
Differentiating $F$ gives
\begin{equation}
J_F(x) \;=\; \sum_{i\in\mathcal{S}} g_i\,H_i^\top J_{\phi_i}(H_i x) H_i
\;+\;
\underbrace{\sum_{i\in\mathcal{S}} E_i(x)\, (\nabla g_i(x))^\top}_{\text{router-derivative terms}}.
\label{eq:jacobian_full}
\end{equation}

Here, (\ref{eq:jacobian_full}) separates the mixed Jacobian into a structural view-mixing term and a router-derivative term. 
The first term captures the stable geometric mixing of the expert cores, which is our main focus. The router term contributes additional local sensitivity, bounded in scale by the router logits (e.g., by $\|W_g\|_2$ for a linear router), and can be controlled by temperature or logit regularization.

Each $H_i$ is orthogonal, so conjugation preserves spectral norms ($\|H_i^\top A H_i\|_2 = \|A\|_2$), and the mixture is a sum of \emph{norm-preserving} conjugations rather than unrelated Jacobians.
To see what HR structure controls, we decompose each core Jacobian into an isotropic and an anisotropic part:
\begin{equation}
J_{\phi_i}(H_i x) \;=\; \beta_i(x)\,I \;+\; \Delta_i(x),
\qquad
\beta_i(x) \;=\; \tfrac{1}{d}\operatorname{tr}\!\big(J_{\phi_i}(H_i x)\big),
\label{eq:isotropic_split}
\end{equation}
where $\Delta_i(x)$ is trace-free. The structural term of the mixture then becomes
\begin{align}
\sum_{i\in\mathcal{S}} g_i\,H_i^\top J_{\phi_i}(H_i x) H_i
&=
\underbrace{\bar{\beta}\,I}_{\text{isotropic}}
\;+\;
\underbrace{\sum_{i\in\mathcal{S}} g_i\,H_i^\top \Delta_i H_i}_{D\;=\;\text{anisotropic residual}},
\label{eq:mixture_split}
\end{align}
where $\bar{\beta} = \sum_i g_i \beta_i$.
The isotropic component is perfectly conditioned.
The anisotropic residual $D$ satisfies $\|D\|_2 \le \sum_i g_i\,\|\Delta_i\|_2$ by norm invariance and triangle inequality, but this bound holds for \emph{any} orthogonal views.
The question that determines mixing quality is whether the anisotropic residuals from different experts interfere constructively (inflating $\|D\|$) or cancel out?

\textbf{Cross-term structure under HR mixing.}
This is where anti-commutativity enters.
Expanding $\|D\|_F^2$, the answer depends on cross-terms $X_{ij} = \langle H_i^\top \Delta_i H_i,\, H_j^\top \Delta_j H_j\rangle_F$ between distinct experts:
$\|D\|_F^2 \;=\; \sum_{i\in\mathcal{S}} g_i^2\, \|\Delta_i\|_F^2 \;+\; 2 \sum_{\substack{i < j \\ i,j\in\mathcal{S}}} g_i\, g_j\, X_{ij}.$ 
Each cross-term reduces to a conjugation by the HR product $P_{ij} = H_j H_i$:
$X_{ij} \;=\; \langle \Delta_i,\; P_{ij}^\top \Delta_j\, P_{ij}\rangle_F.$
Anti-commutativity forces $P_{ij}$ to be skew-symmetric, which means $A \mapsto P_{ij}^\top A\, P_{ij}$ has balanced $\pm 1$ eigenspaces of dimension $d^2/2$ each.
When two experts share the same perturbation, $X_{ij}$ equals the energy of that perturbation in the $+1$ eigenspace minus its energy in the $-1$ eigenspace (Prop.~\ref{prop:cross_term}), so the two terms cancel when the energy is evenly split.
For independently learned cores, small cross-terms therefore depend on the perturbations being roughly balanced across the two eigenspaces. We state this as an assumption in \S\ref{sec: cross-term control} and test it in \S\ref{sec: cross-term measurements} by measuring the interaction between trained experts.

\begin{wraptable}{r}{0.58\textwidth}
\centering
\setlength{\tabcolsep}{0.9pt}
\vspace{-10pt}
{\footnotesize
\caption{\footnotesize Subject-driven generation on DreamBooth (SD~1.5). * = metrics from prior work. STODA performs on par with, or exceeds all baselines at $\sim$6--15$\times$ fewer parameters.}
\label{tab:dreambooth}
\vspace{-10pt}
\begin{tabular}{lccccc}
\toprule
\textbf{Method} & \textbf{\#params} & \textbf{DINO}$\uparrow$ & \textbf{CLIP-I}$\uparrow$ & \textbf{CLIP-T}$\uparrow$ & \textbf{LPIPS}$\uparrow$ \\
\midrule
Real Images & - & $0.703$ & $0.864$ & - & $0.695$ \\
DreamBooth* & $859$M & $0.614$ & $0.778$ & $0.239$ & $0.737$ \\
LoRA* & $25.2$M & $0.613$ & $0.765$ & $0.237$ & $0.744$ \\
OFT* & $23.3$M & $0.632$ & $0.785$ & $0.237$ & $0.746$ \\
\cellcolor{Gray}STODA & \cellcolor{Gray}$1.6$M/$4.1$M & \cellcolor{Gray}$\bm{0.634}$ & \cellcolor{Gray}$\bm{0.801}$ & \cellcolor{Gray}$\bm{0.242}$ & \cellcolor{Gray}$0.743$ \\
\bottomrule
\end{tabular}
\vspace{-12pt}
}
\end{wraptable}
\textbf{Remark.} Existing exact compositionality results rely on constrained algebraic settings.
\citet{tian2025composing} obtains a global composition result for Abelian-group reasoning because that task admits a Fourier decomposition which diagonalizes the objective. Large-scale diffusion models admit no such decomposition.
We instead give algebraic statements through Prop.~\ref{prop:orthogonal_views}, Prop.~\ref{prop:hr_mixing}, Thm.~\ref{thm:anti_collapse} and identify the local constraint that the nonlinear architecture inherits from these results.
Finally, note that the Jacobians above measure local sensitivity across the token space at a fixed point in parameter space: they describe function space, not evolution over training steps.
This geometric structure prevents expert redundancy prior to any gradient update step. This separates STODA from diversity induced by a training heuristic such as an auxiliary load-balancing loss.

%% file: sec/experiments2.tex
\section{Experiments}

We evaluate STODA on three tasks: sub\-ject-driven generation (\S\ref{sec:subject}), style fine-tuning (\S\ref{sec:style}), and human preference alignment (\S\ref{sec:dpo}).
For our experiments, STODA uses 1 shared and 7 routed experts with random HR assignments.
While our mixing theory generally applies to top-$k$ routing, we evaluate under stricter top-1 routing.
We treat this as a conservative stress test: eliminating the capacity benefits of multi-expert blending strictly isolates and demonstrates the inherent efficacy of the individual HR orthogonal views.
We use two tensor-train cores per expert (bond dimension 2), and HR view assignments drawn at random.
For the experimental dimensions, $\rho(320)=12$ (SD~1.5, max.\ 11 generators) and $\rho(1152)=16$ (PixArt-$\Sigma$, max.\ 15 generators), so our 7 routed experts are comfortably within both bounds.
Additional experiments/ablations/datasets are in the appendix.

\subsection{Preserve Subject Identity under Strict Parameter Constraints}
\label{sec:subject}

\begin{wrapfigure}[21]{r}{0.5\textwidth}
    \centering
    \vspace{-15pt}
    \includegraphics[width=0.99\linewidth]{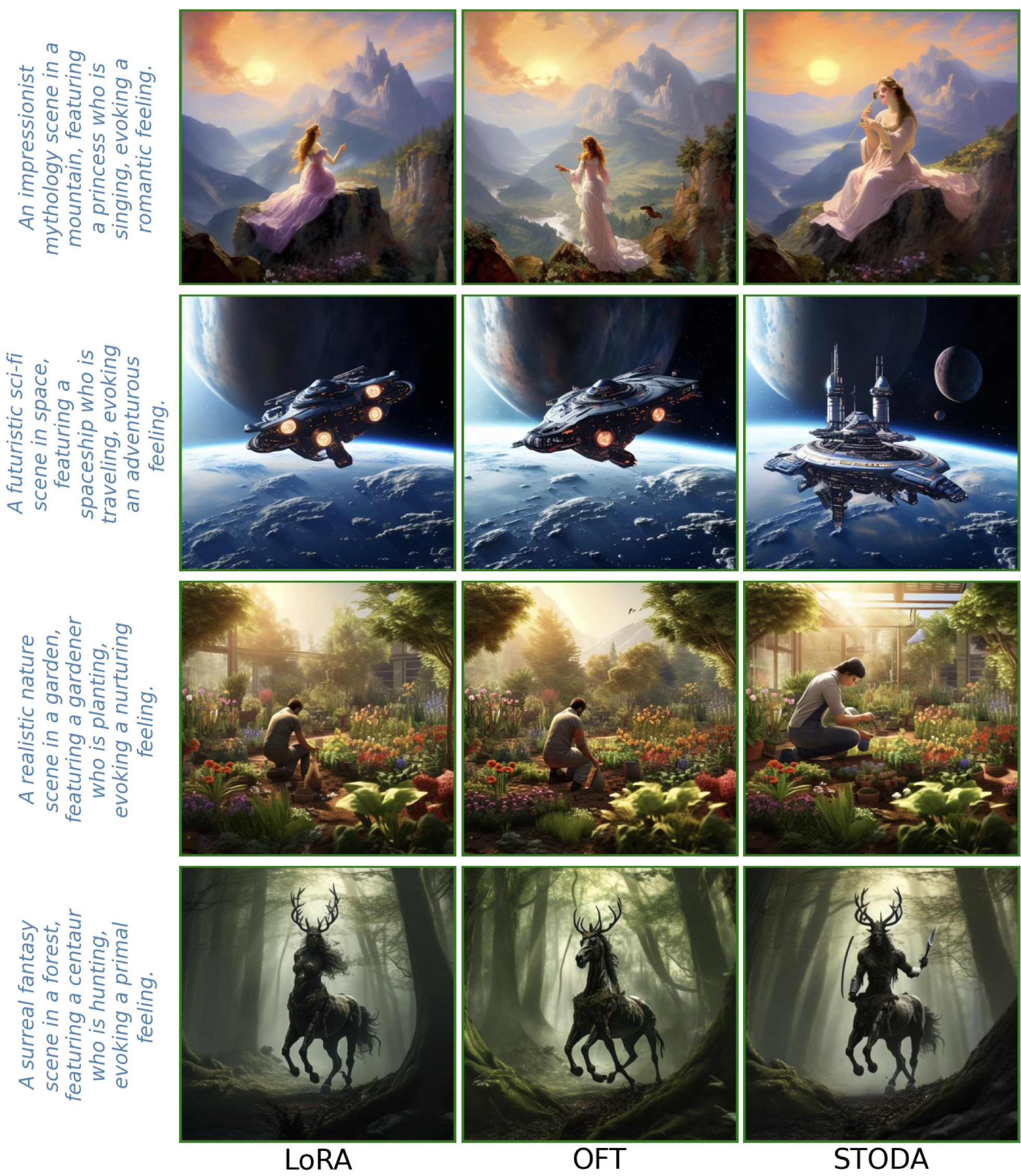}
    \vspace{-15pt}
    \caption{\scriptsize DPO-aligned generation (PixArt-$\Sigma$). STODA gives better subject staging, contrast, and prompt binding compared to LoRA and OFT.}
    \label{fig:dpo}
\end{wrapfigure}

We fine-tune attention blocks of Stable Diffusion v1.5~\citep{rombach2022highresolutionimagesynthesislatent} on the DreamBooth dataset~\citep{ruiz2022dreambooth} using the reconstruction and prior preservation loss as described in \citet{ruiz2022dreambooth}. We train for 1000 iterations with $\lambda=1$ (lr  $=3\!\times\!10^{-3}$). We use the evaluation setup from \citet{qiu2024controllingtexttoimagediffusionorthogonal} and report the baseline numbers from their work.
Table~\ref{tab:dreambooth} presents the subject fidelity (DINO, CLIP-I), prompt fidelity (CLIP-T), and diversity (LPIPS) of the generated images. STODA performs on par or better with $1.6$M active / $4.1$M total parameters: around $15\times$ fewer active parameters than LoRA and OFT.

\begin{figure}[tb!]
    \centering
    \includegraphics[width=\linewidth]{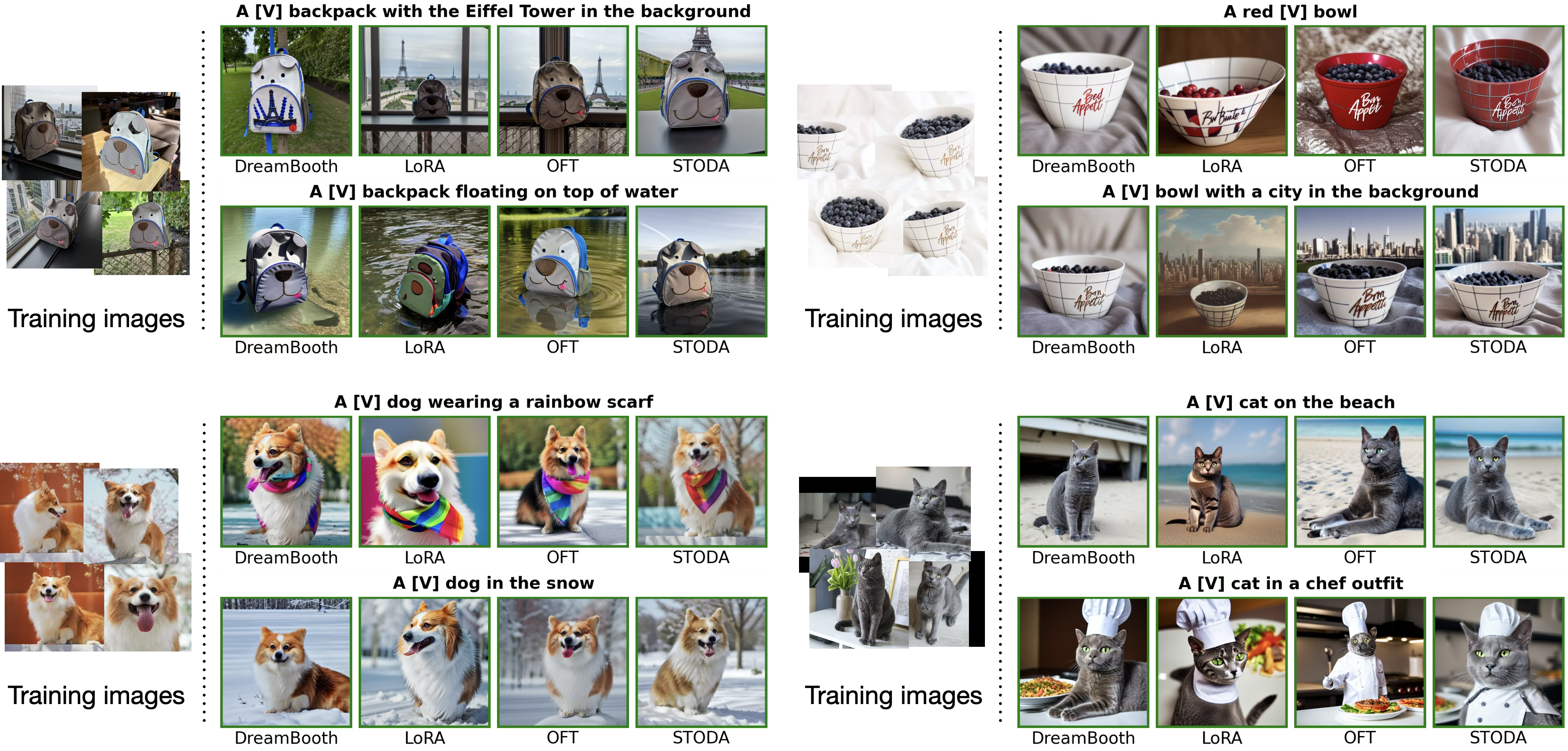}
    \caption{\footnotesize Subject-driven generation (SD~1.5). STODA preserves subject identity but follows the prompt (at a fraction of parameter cost). Models trained once per subject.}
    \label{fig:gen_images_db}
    \vspace{-10pt}
\end{figure}

Fig.~\ref{fig:gen_images_db} shows some representative results. We see that while DreamBooth overfits to subject appearance, LoRA loses subject identity (backpack, bowl) and OFT distorts subjects (dog, cat). STODA preserves both subject detail and prompt fidelity at a lower cost per token.

\begin{table}[!bt]
\centering
\setlength{\tabcolsep}{0.9pt}
\footnotesize
\caption{\footnotesize Style fine-tuning. STODA achieves the best average FID with a competitive CLIP score.\label{tab:styles fine tuning}}
\vspace{-10pt}
\begin{tabular}{ll c c cc cc cc cc cc cc c c}
\toprule
& \multirow{2}{*}{\textbf{Method}} & \multirow{2}{*}{\textbf{\makecell{Active \\ params}}} & \multirow{2}{*}{\textbf{\makecell{Total \\ params}}}  & \multicolumn{2}{c}{\textbf{Barbie}} & \multicolumn{2}{c}{\textbf{Cyberpunk}} & \multicolumn{2}{c}{\textbf{Element}} & \multicolumn{2}{c}{\textbf{Expedition}} & \multicolumn{2}{c}{\textbf{Hornify}} & \multicolumn{2}{c}{\textbf{Average}} \\
\cmidrule(lr){5-6} \cmidrule(lr){7-8} \cmidrule(lr){9-10} \cmidrule(lr){11-12} \cmidrule(lr){13-14} \cmidrule(lr){15-16}
& & & & FID$\downarrow$ & CLIP$\uparrow$ & FID$\downarrow$ & CLIP$\uparrow$ & FID$\downarrow$ & CLIP$\uparrow$ & FID$\downarrow$ & CLIP$\uparrow$ & FID$\downarrow$ & CLIP$\uparrow$ & FID$\downarrow$ & CLIP$\uparrow$ \\
\midrule
\multirow{5}{*}{\rotatebox{90}{PixArt}} & LoRA & 10.3M & 10.3M & 180.4 & \textbf{30.2} & 118.8 & 28.6 & 149.5 & 26.7 & 134.9 & 26.4 & 169.9 & 26.6 & 150.7 & 27.7 \\
& OFT & 12.3M & 12.3M & 170.5 & 30.1 & 123.3 & 29.0 & 165.7 & \textbf{27.6} & 132.6 & \textbf{26.8} & 164.9 & \textbf{26.9} & 151.4 & \textbf{28.0} \\
& MixLoRA & 6.2M & 10.3M & 175.9 & 30.1 & 120.2 & 28.6 & 166.3 & 26.6 & 137.4 & 26.6 & 174.5 & 26.5 & 154.8 & 27.6 \\
& FlyLoRA & 5.7M & 10.3M & 173.1 & 29.8 & 121.0 & 28.8 & 155.9 & 26.8 & 133.5 & 26.3 & 169.9 & 26.7 & 150.6 & 27.7 \\
& \cellcolor{Gray}STODA & \cellcolor{Gray}5.7M & \cellcolor{Gray}10.3M & \cellcolor{Gray}\textbf{170.3} & \cellcolor{Gray}29.6 & \cellcolor{Gray}\textbf{111.9} & \cellcolor{Gray}\textbf{29.1} & \cellcolor{Gray}\textbf{131.6} & \cellcolor{Gray}27.0 & \cellcolor{Gray}\textbf{127.2} & \cellcolor{Gray}26.5 & \cellcolor{Gray}\textbf{151.3} & \cellcolor{Gray}26.5 & \cellcolor{Gray}\textbf{138.5} & \cellcolor{Gray}27.8 \\
\midrule
\multirow{5}{*}{\rotatebox{90}{SANA}} & LoRA & 10.3M & 10.3M & 189.5 & 31.9 & 127.8 & \textbf{29.6} & 129.5 & 26.6 & 145.5 & 27.6 & 177.1 & 27.9 & 153.9 & 28.7 \\
& OFT & 12.3M & 12.3M & 184.3 & 31.7 & 124.7 & 29.4 & 133.4 & \textbf{27.7} & 140.8 & 27.9 & 164.3 & 27.7 & 149.5 & \textbf{28.9} \\
& MixLoRA & 6.2M & 10.3M & 186.8 & \textbf{32.0} & 127.3 & 29.5 & 130.9 & 27.1 & 145.7 & 27.8 & 176.5 & 28 & 153.4 & 28.8 \\
& FlyLoRA & 5.7M & 10.3M & 186.3 & 31.5 & 124.2 & 29.3 & 131.7 & 27.1 & 138.2 & 27.3 & 164.2 & 27.6 & 148.9 & 28.5 \\
& \cellcolor{Gray}STODA & \cellcolor{Gray}5.7M & \cellcolor{Gray}10.3M & \cellcolor{Gray}\textbf{183.4} & \cellcolor{Gray}\textbf{32.0} & \cellcolor{Gray}\textbf{124.1} & \cellcolor{Gray}29.5 & \cellcolor{Gray}\textbf{128.0} & \cellcolor{Gray}26.6 & \cellcolor{Gray}\textbf{139.1} & \cellcolor{Gray}\textbf{28.3} & \cellcolor{Gray}\textbf{163.2} & \cellcolor{Gray}\textbf{28.1} & \cellcolor{Gray}\textbf{147.6} & \cellcolor{Gray}\textbf{28.9} \\
\midrule
\multirow{5}{*}{\rotatebox{90}{NitroT}} & LoRA & 10.3M & 10.3M & 255.2 & 26.1 & 200.8 & 25.7 & 245.2 & 24.3 & 239.8 & 23.5 & 213.6 & 25.5 & 230.9 & 25.0 \\
& OFT & 12.3M & 12.3M & 256.6 & 26.6 & 198.2 & 25.9 & 242.5 & 24.8 & 229.1 & 24.3 & 214.7 & 25.9 & 228.2 & 25.5 \\
& MixLoRA & 6.2M & 10.3M & 255.9 & 26.2 & 203.4 & 25.7 & 245.9 & \textbf{25.0} & 240.3 & 23.6 & 213.5 & 25.3 & 231.8 & 25.2 \\
& FlyLoRA & 5.7M & 10.3M & 254.5 & 26.3 & 199.5 & 25.8 & 247.8 & 24.6 & \textbf{224.4} & 24.2 & 214.5 & 25.6 & 228.1 & 25.3 \\
& \cellcolor{Gray}STODA & \cellcolor{Gray}5.7M & \cellcolor{Gray}10.3M & \cellcolor{Gray}\textbf{253.1} & \cellcolor{Gray}\textbf{27.0} & \cellcolor{Gray}\textbf{197.8} & \cellcolor{Gray}\textbf{26.0} & \cellcolor{Gray}\textbf{240.9} & \cellcolor{Gray}24.3 & \cellcolor{Gray}229.5 & \cellcolor{Gray}\textbf{24.5} & \cellcolor{Gray}\textbf{212.6} & \cellcolor{Gray}\textbf{26.0} & \cellcolor{Gray}\textbf{226.8} & \cellcolor{Gray}\textbf{25.6} \\
\bottomrule
\end{tabular}
\vspace{-12pt}
\end{table}

\subsection{Style Fine-tuning/Adaptation}
\label{sec:style}

We fine-tune three architectures: PixArt-$\Sigma$~\citep{chen2024pixartsigma}, SANA~\citep{xie2024sanaefficienthighresolutionimage}, and Nitro-T~\citep{haridas2025nitrot} on five style datasets from CIVITAI~\citep{mnemic2024lora} (BarbieCore, Cyberpunk, ElementFire, Expedition, Hornify). All attention matrices are adapted.
We provide all the hyperparameters used for this experiment in \S\ref{sec:style tuning appendix}.
PixArt-$\Sigma$ uses a diffusion loss. SANA and Nitro-T use flow matching. 
Table~\ref{tab:styles fine tuning} shows that STODA achieves the best average FID across all three architectures with a competitive CLIP score, at the same total parameter count as LoRA but $\sim$50\% lower active parameters per token.
Also, STODA improves on recent MoE-PEFT baselines, including MixLoRA \citep{li2024mixloraenhancinglargelanguage} and FlyLoRA \citep{zou2026flylora}, on average. This shows that the diversity induced by HR views provides more stable expert specialization than the statistical or implicit routing heuristics used in prior work.
We repeat the comparison with LoRA and FlyLoRA over three seeds on three backbones and three datasets (\S\ref{sec: seeded baselines}). STODA has the best FID in all nine settings. We also compare STODA with the orthogonality-based OMoE~\citep{feng2025omoe} in all nine settings (\S\ref{sec: omoe}) and observe that STODA achieves lower FID in all the cases.
Some of the gain over LoRA comes from the tensor-train core. A dense tensor train already improves on LoRA, and the HR views allow a sparse mixture of tensor trains to match it with about half the active parameters (Table~\ref{tab:incremental}).

\begin{figure}[tb!]
    \centering
    \includegraphics[width=\linewidth]{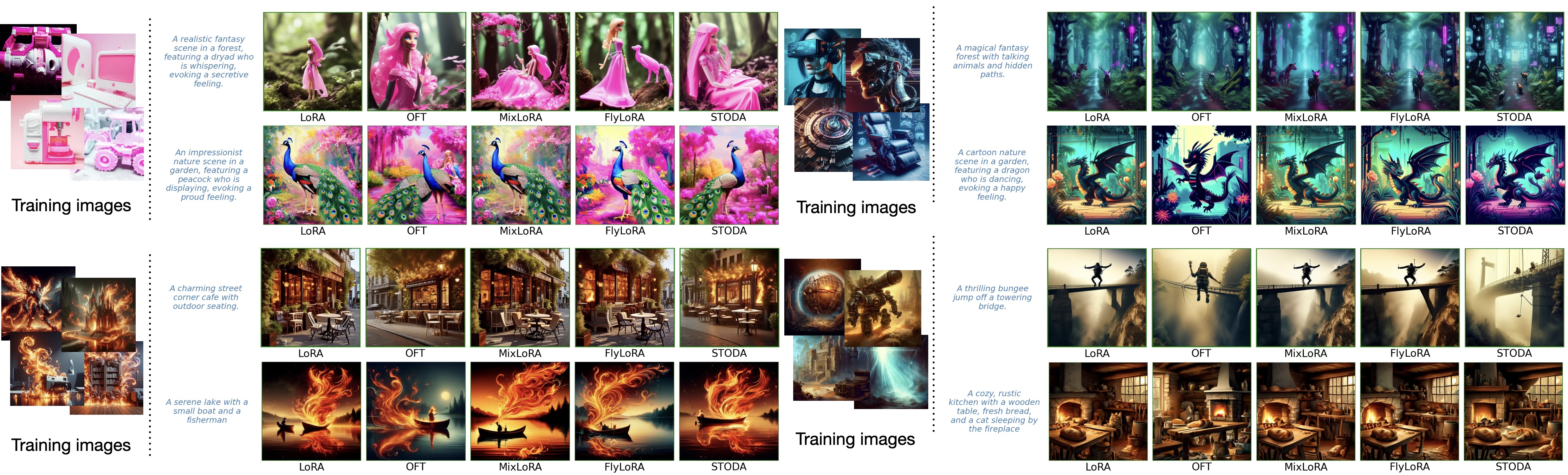}
    \vspace{-10pt}
    \caption{\footnotesize Style fine-tuning with different methods. STODA shows stronger style alignment and prompt adherence than baselines. Best viewed in color, zoomed in.}
    \vspace{-10pt}
    \label{fig:gen_images_style}
\end{figure}

Fig.~\ref{fig:gen_images_style} shows visually that STODA produces better style alignment and color fidelity while adhering closely to the prompt.

 We note that the absolute FID scores in this setting are relatively high. This is a natural result of evaluating on the small-scale reference sets (156–440 images) standard in style adaptation literature \citep{hu2025sarahighefficientdiffusionmodel}. The relative margin between PEFT methods, corroborated by CLIP and FID scores, provides a comparison of the performance of various methods.

\subsection{Human Preference Alignment with DPO}
\label{sec:dpo}

We fine-tune PixArt-$\Sigma$ with the Diffusion-DPO objective~\citep{wallace2023diffusionmodelalignmentusing} on the Pick-a-Pic dataset~\citep{kirstain2023pickapic} to align generations with human preferences. Adapters are added to all attention matrices while the backbone model remains frozen.
Fig.~\ref{fig:dpo} shows that STODA gives better subject staging (centered composition, stronger contrast) and stricter prompt binding (accurately representing complex subjects) compared to LoRA and OFT, but maintains parameter efficiency. Table~\ref{tab:dpo_quant} in \S\ref{sec: dpo quantitative} reports human-preference metrics (ImageReward, Aesthetic-v2, PickScore, HPSv2) on these generations, where STODA ranks first on three of the four (coming in a close second on Aesthetic-v2).

\begin{wrapfigure}[12]{r}{0.35\textwidth}
  \centering
  \vspace{-30pt}
  \includegraphics[width=\linewidth]{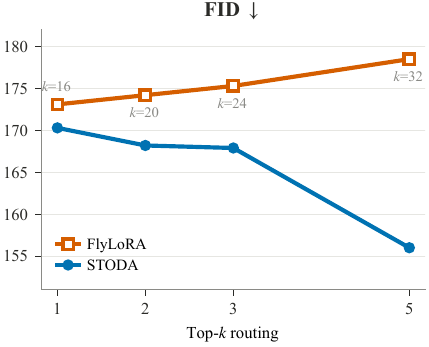}
  \vspace{-15pt}
  \caption{\footnotesize  Multi-expert scaling. STODA consistently improves as more experts are activated.}
  \label{fig:topk_scaling}
\end{wrapfigure}

\textbf{Expert utilization and diversity.}
Fig.~\ref{fig:expert selection probability} shows the routing distribution across experts. With {\bf no} auxiliary load-balancing loss, STODA achieves near-uniform expert utilization. Beyond utilization, we also measure functional diversity directly: over a batch of $1024$ evaluation tokens we sample the local expert Jacobians $J_{E_i}(x)$ and compute their normalized Frobenius inner product $\mathrm{Sim}(J_i,J_j) = \langle J_i, J_j\rangle_F/(\|J_i\|_F\,\|J_j\|_F)$ for $i\neq j$, obtaining $0.0007 \pm 0.0003 \approx 0$. Balanced routing is therefore accompanied by genuinely distinct expert functions, not merely balanced traffic. We show that HR structure plays a crucial role in expert diversity by comparing it to other orthogonal matrices in \S\ref{ref:does the hr structure matter}.
This comparison covers two backbones and two datasets, with three seeds each. We observe that HR views lower the FID by $2.2$--$8.8$ relative to the identity map and by $0.95$--$2.70$ relative to dense random orthogonal views. HR views achieve this while running $3.5\times$ faster than one with dense random orthogonal views.

\noindent\textbf{Multi-expert mixing.}
Our main experiments use top-1 routing, which already activates two experts ($E_0$ plus one routed). To test whether the advantage persists as more experts mix, we change $k=1,2,3, \text{and } 5$ and compare against FlyLoRA at matched active-parameter budgets (Fig.~\ref{fig:topk_scaling}). STODA improves monotonically in FID, whereas FlyLoRA degrades over the same range. Added capacity therefore helps only when the additional experts are distinct; without this, mixing more active experts causes destructive interference.

\textbf{Application to Language Models.}
To test whether the benefits of STODA extend to Language modeling, we instruction-tune Qwen-3 4B on the Alpaca dataset and evaluated on the LM Evaluation Harness. STODA obtains the best average score on eight benchmarks, against LoRA at roughly $27\%$ fewer total and $63\%$ fewer active parameters. The full table is available in Table~\ref{tab:llm}.
While diffusion fine-tuning remains our focus, these results and the pre-training study (\S\ref{sec: Applying STODA to Diffusion Pre-Training}) provide preliminary evidence that the construction extends beyond diffusion fine-tuning.

%% file: sec/related_work.tex
\vspace{-2mm}
\section{Related Work}
\vspace{-2mm}
\label{sec: related work}

\textbf{Parameter-Efficient Fine-Tuning.}
PEFT methods adapt large foundational models without full retraining by injecting lightweight, trainable parameters into a frozen backbone.
Techniques such as Adapters \citep{houlsby2019parameterefficienttransferlearningnlp, pfeiffer-etal-2020-adapterhub, mahabadi2021compacter}, Prefix-Tuning \citep{li-liang-2021-prefix, lester-etal-2021-power}, and Low-Rank Adaptation  \citep{hu2022lora} were initially popularized in natural language processing.
Recently, these methods have seen widespread use in text-to-image diffusion models. Frameworks like DreamBooth \citep{ruiz2022dreambooth}, ControlNet \citep{zhang2023adding}, and T2I-Adapter \citep{mou2024t2iadapter} leverage PEFT for efficient subject personalization and spatial conditioning of massive U-Net and DiT architectures.

\textbf{Mixture-of-Experts in PEFT.} The MoE paradigm scales capacity by routing tokens to specialized subnetworks \citep{fedus2022switchtransformersscalingtrillion, dai2024deepseekmoeultimateexpertspecialization}, an approach extended to low-rank adaptation \citep{zadouri2023pushingmixtureexpertslimit, dou2024loramoealleviateworldknowledge, li2024mixloraenhancinglargelanguage, zou2026flylora}.
A persistent challenge across these architectures is expert collapse, where the router converges to favoring a few experts and the imbalance is self-reinforcing \citep{shazeer2017outrageouslylargeneuralnetworks}.
To prevent collapse, existing MoE-PEFT methods use auxiliary load-balancing losses to enforce uniform utilization \citep{li2024mixloraenhancinglargelanguage, zadouri2023pushingmixtureexpertslimit, shazeer2017outrageouslylargeneuralnetworks} or learned diversity \citep{zou2026flylora}.
A second line of work encourages expert diversity through orthogonality: OMoE~\citep{feng2025omoe} applies Gram--Schmidt to the expert outputs of each token, MoORE~\citep{yuan2025moore} builds orthogonal rank-one experts from the SVD of the pretrained weight, and D$^2$MoRA~\citep{zuo2026d2mora} adds an orthogonality penalty on the low-rank factors to the training loss.
In contrast, STODA introduces algebraic diversity. By imposing structural constraints that guarantee the geometric distinctness of expert inputs before any learning occurs, STODA is the first MoE-PEFT method to derive its anti-collapse characterization directly from a closed algebraic structure (Clifford algebra $\mathrm{Cl}(0,s)$).

\noindent \textbf{Hurwitz-Radon Matrices.}
The Hurwitz-Radon (HR) family is primarily used in the algebraic problem of composing quadratic forms \citep{Shapiro+2000}.
The HR family is linked to Clifford algebra $\mathrm{Cl}(0,s)$, anti-commutation of generators gives the backbone for STODA's expert diversity. This aligns with recent work leveraging geometric algebra in ML, such as the use of Clifford layers \citep{pencecomposing,brandstetter2022clifford,xia2025fast} and using ``convex lifting'' of non-convex models using Clifford algebra \citep{pilanci2024complexity,wang2024randomized}.
There is also interesting work on efficiency under the {\em Look Ma, No Matrices} framework \citep{look-ma} in computer graphics, substituting dense compute with structured algebraic operations.

%% file: sec/conclusions.tex
\vspace{-2mm}
\section{Conclusions}
\vspace{-2mm}

We described STODA, a structured MoE adapter for diffusion model fine-tuning that uses the HR family to provide each expert with an algebraically distinct view of the input token. The view--core--unview design
inherits exact algebraic properties from the HR views, and these properties give a characterization of collapse for linear cores. Our main results are:
pointwise orthogonal expert inputs (Prop.~\ref{prop:orthogonal_views}), non-degenerate view mixing (Prop.~\ref{prop:hr_mixing}), structural resistance to expert collapse via Clifford algebra theory (Thm.~\ref{thm:anti_collapse}, Prop.~\ref{prop:pairwise_sep}), and
an exact cross-term decomposition for identical core perturbations (Prop.~\ref{prop:cross_term}).
Empirically, STODA matches or outperforms LoRA, OFT, etc. across subject-driven generation, style adaptation, and preference alignment at a fraction of the active parameter cost.
Deploying STODA on other modalities (language, video) and to pretraining-scale MoE remains an interesting direction.

%% file: sec/appendix.tex
\section*{Appendix}
In this Appendix, we provide the proofs for the theory and additional details related to the experiments reported in the main paper.
In Section \ref{sec: Proofs for the Propositions and Theorem 1}, we derive the proofs for the propositions and theorem stated in the main paper,
extend Thm.~\ref{thm:anti_collapse} to independently learned cores (Prop.~\ref{prop:pairwise_sep}), and measure the cross-terms between the trained experts (\S\ref{sec: cross-term measurements}).
Section \ref{sec: Algorithms for STODA Adapter and Expert} provides the algorithms for the STODA Adapter module and the experts, showing the steps where the view-core-unview operations are performed.
In Section \ref{sec: Hardware-Aligned Dimensionality and Arbitrary Dimensions}, we describe how STODA handles different dimensions in modern architectures.
In Section \ref{ref:does the hr structure matter}, we replace the HR views with different orthogonal matrices and observe that HR gives the lowest expert overlap and the best FID
The same section constructs STODA step by step from a single tensor train to show what each component will contribute.
In Section~\ref{sec: seeded baselines}, we compare STODA with LoRA and FlyLoRA over three random seeds. Section~\ref{sec: omoe} discusses methods that use orthogonality to diversify experts and compares STODA with OMoE.
Section \ref{sec: training stability} demonstrates the stability of training with STODA using a few examples from subject-based generation.
In Section \ref{sec: Applying STODA to Diffusion Pre-Training}, we show that the idea of HR based expert design is not just restricted to fine-tuning, but applies to pre-training as well.
Section \ref{sec: dpo quantitative} reports human preference metrics for the DPO-aligned models, where STODA ranks first on three of the four metrics and a close second on the Aesthetic-v2 score.
In Section \ref{sec: llm}, we instruction-tune a language model with STODA and show that the benefits of HR based experts are not limited to image generation.
Section \ref{sec: matched params} compares a single STODA expert against LoRA at equal trainable parameter counts. We observe that the margin widens as the budget grows.
In Section \ref{sec: sensitivity}, we vary the random seed, the number of routed experts, and the router initialization, and observe that STODA is not sensitive to the HR view assignment.
Section \ref{sec: Performance vs Bonding Dimension} analyzes the performance of STODA as a function of the bonding dimension. We observe that the performance improves in general as we increase the bonding dimension.
In Section \ref{sec: hr vs random orthogonal matrix, computational time}, we compare the computational performance of HR matrices and random orthogonal matrices and observe that HR matrices perform much better than random orthogonal matrices.
Section \ref{sec: experiment details} provides additional details and generated images that were omitted in the main text.
In Section \ref{sec: limitations}, we discuss the limitations of our theory and experiments, including the gap between the linear core analysis and the nonlinear model we implement.

\section{Proofs for the Propositions and Theorem 1}
\label{sec: Proofs for the Propositions and Theorem 1}

\begin{proof}[Proof of Proposition~\ref{prop:orthogonal_views}]
For any $x \in \mathbb{R}^d$ and $H_i$ in the HR family, we have

(i) 
\begin{align*}
\langle H_i x, x\rangle
    &= x^\top H_i^\top x \\
    &= -x^\top H_i x
\end{align*}
Since $H_i$ is skew-symmetric, $x^\top H_i x = 0$ for all~$x$.

(ii)
\begin{align*}
\langle H_i x, H_j x\rangle 
    &= x^\top H_i^\top H_j\, x  \\
    &= -x^\top (H_i H_j)\, x
\end{align*}
Now $(H_i H_j)^\top = H_j^\top H_i^\top = (-H_j)(-H_i) = H_j H_i = -H_i H_j$, so $H_i H_j$ is skew-symmetric and the quadratic form vanishes.

(iii)
\begin{align*}
\|H_i x\|^2 
    &= x^\top H_i^\top H_i\, x \\
    &= x^\top x && \text{since } H_i^\top H_i = I.\\
    &= \|x\|^2 
\end{align*}
\end{proof}

\begin{proof}[Proof of Proposition~\ref{prop:hr_mixing}]
By definition of an HR family, we have $H_i^\top H_i = I$, $H_i^\top = -H_i$, and $H_i H_j = -H_j H_i$ for all $i \neq j$.
This implies $H_i^2 = -I$. Now, we expand $M^\top M$ using $H_i^\top = -H_i$. Distributing the terms, the linear cross-terms cancel exactly, giving us
\begin{align*}
M^\top M &= \alpha_0^2 I + \alpha_0 \sum_{j=1}^N \alpha_j H_j - \alpha_0 \sum_{i=1}^N \alpha_i H_i - \sum_{i=1}^N \sum_{j=1}^N \alpha_i \alpha_j H_i H_j \\
&= \alpha_0^2 I - \sum_{i=1}^N \sum_{j=1}^N \alpha_i \alpha_j H_i H_j
\end{align*}
We split the remaining sum into diagonal ($i = j$) and off-diagonal ($i \neq j$) components:$$M^\top M = \alpha_0^2 I - \sum_{i=1}^N \alpha_i^2 H_i^2 - \sum_{i < j} \alpha_i \alpha_j (H_i H_j + H_j H_i)$$Applying $H_i^2 = -I$ and the anti-commutativity property $H_i H_j + H_j H_i = 0$, the off-diagonal terms vanish:
$$M^\top M = \alpha_0^2 I + \sum_{i=1}^N \alpha_i^2 I = \Big(\sum_{i=0}^N \alpha_i^2\Big) I$$
This completes the proof.
\end{proof}

\begin{proof}[Proof of Theorem~\ref{thm:anti_collapse}]
Since $E_0(x) = Ax$, the condition $E_0 = E_i$ requires $H_i^\top A\, H_i = A$ for all $i$.
Using $H_i^\top = -H_i$, this means $(-H_i)\, A\, H_i = A$.
We left-multiply by $H_i^\top = -H_i$:
\begin{align*}
    (-H_i)(-H_i)\, A\, H_i &= (-H_i)\, A \\
    \llap{$\Longrightarrow$\qquad} H_i^2\, A\, H_i &= -H_i\, A \\
    \llap{$\Longrightarrow$\qquad} -A\, H_i &= -H_i\, A,
\end{align*}
using $H_i^2 = -I$.
Therefore $A\, H_i = H_i\, A$ for all $i$: the matrix $A$ commutes with every generator. The set of such matrices forms the commutant of the representation $\{H_1,\ldots,H_s\}$ on $\mathbb{R}^d$. By the Artin--Wedderburn theorem, this commutant has dimension at most $(d/d_{\mathrm{irr}})^2 \cdot \dim_{\mathbb{R}}(D)$, where $D\in\{\mathbb{R},\mathbb{C},\mathbb{H}\}$ is the Schur division algebra determined by $s\bmod 8$.
For $s=7$ (used in experiments): $d_{\mathrm{irr}}=8$ and $D=\mathbb{R}$, giving a commutant of dimension at most $(d/8)^2$, which is $\frac{1}{64}\approx 1.6\%$ of the full parameter space $d^2$.
\end{proof}

\begin{table}[tb!]
\centering
\small
\caption{Summary of theoretical guarantees. The first three results hold for all routing regimes; cross-term control becomes active under top-$k$ with $k\ge 2$.}
\label{tab:theory_summary}
\begin{tabular}{lll}
\toprule
\textbf{Result} & \textbf{Guarantee} & \textbf{Regime} \\
\midrule
Prop.~\ref{prop:orthogonal_views} & Pointwise orthogonal expert inputs & All \\
Prop.~\ref{prop:hr_mixing} & Scaled isometry under view mixing & All \\
Thm.~\ref{thm:anti_collapse} & Collapse $\Rightarrow$ core in $\sim$1.6\% of param.\ space & All \\
Prop.~\ref{prop:cross_term} & Exact cross-term decomposition (identical perturbations) & $\ge 2$ experts (including $E_0$)\\
Prop.~\ref{prop:pairwise_sep} & Pairwise separation of independent TT cores & All \\
\bottomrule
\end{tabular}
\end{table}

\subsection{Cross-term control for top-\texorpdfstring{$k$}{k} HR mixing}
\label{sec: cross-term control}
While the structural views in STODA are pointwise orthogonal, stable mixing further requires that the anisotropic residuals of different experts do not interfere constructively.
Because the HR matrices anti-commute, the map $\mathcal{C}_{P_{ij}}$ is an isometric involution whose two eigenspaces have the same dimension. Prop.~\ref{prop:cross_term} uses this to write the cross-term of two identical perturbations as the difference of their energies in the two eigenspaces. For independently learned cores, the cross-terms are small only if the perturbations are roughly balanced between the eigenspaces. We check this condition on the trained experts in \S\ref{sec: cross-term measurements}.
More precisely

\begin{proposition}[Cross-term control under top-$k$ HR mixing]
\label{prop:cross_term}

\noindent Let $\{H_1,\ldots,H_s\}$ be an HR family. For each pair $i\neq j$, let $P_{ij}=H_jH_i$. Then:
\begin{enumerate}[label=(\roman*), font=\bfseries, align=left, leftmargin=*]
\item $P_{ij}$ is skew-symmetric and orthogonal, with $P_{ij}^2 = -I$.
\item The superoperator $\mathcal{C}_{P_{ij}}$ is an isometric involution on $\mathbb{R}^{d\times d}$ with eigenvalues $\pm 1$. The $+1$ and $-1$ eigenspaces have equal dimension $d^2/2$.
\item For identical core perturbations $\Delta_i = \Delta_j = \Delta$, the cross-term decomposes as
\begin{equation}
X_{ij} \;=\; \|\Delta_+^{ij}\|_F^2 \;-\; \|\Delta_-^{ij}\|_F^2,
\label{eq:cross_term_decomp}
\end{equation}
where $\Delta = \Delta_+^{ij} + \Delta_-^{ij}$ is the decomposition into the $+1$ and $-1$ eigenspaces of $\mathcal{C}_{P_{ij}}$.
\end{enumerate}
\end{proposition}

\begin{proof}
(i) Skew-symmetry:
\begin{align*}
P_{ij}^\top = (H_jH_i)^\top &= H_i^\top H_j^\top \\
&= (-H_i)(-H_j) \\
&= H_iH_j \\
&= -H_jH_i = -P_{ij}
\end{align*}
, using anti-commutativity. Orthogonality:
$P_{ij}^\top P_{ij} = (-P_{ij})P_{ij} = -P_{ij}^2$. And
\begin{align*}
P_{ij}^2 &= H_jH_iH_jH_i \\
&= -H_jH_jH_iH_i \\
&= -(-I)(-I) = -I
\end{align*}
, again using anti-commutativity in the first step. So $P_{ij}^\top P_{ij} = I$.

(ii) Since $P_{ij}$ is orthogonal, $\mathcal{C}_{P_{ij}}$ is an isometry on $(\mathbb{R}^{d\times d}, \|\cdot\|_F)$. The involution property $\mathcal{C}_{P_{ij}}^2 = \mathrm{id}$ follows from $(P_{ij}^\top)^2 = P_{ij}^2 = -I$; $\mathcal{C}_{P_{ij}}(\mathcal{C}_{P_{ij}}(A)) = (P_{ij}^\top)^2\, A\, P_{ij}^2 = (-I)A(-I) = A$.
So eigenvalues are $\pm 1$. For the dimension count:
in vectorized form, $\mathcal{C}_{P_{ij}}$ acts as $P_{ij}^\top \otimes P_{ij}^\top$, whose trace is $(\operatorname{tr} P_{ij}^\top)^2 = (\operatorname{tr} P_{ij})^2$. Since $P_{ij}$ is skew-symmetric, $\operatorname{tr}(P_{ij})=0$.

Thus $\operatorname{tr}(\mathcal{C}_{P_{ij}}) = \dim(V_+) - \dim(V_-) = 0$, giving $\dim(V_+) = \dim(V_-) = d^2/2$.

(iii) Let $\Delta = \Delta_+ + \Delta_-$ and $\mathcal{C}_{P_{ij}}(\Delta) = \Delta_+ - \Delta_-$. We have
\begin{align*}
\langle \Delta,\, \mathcal{C}_{P_{ij}}(\Delta)\rangle_F &= \langle \Delta_+ + \Delta_-,\, \Delta_+ - \Delta_-\rangle_F \\
&= \|\Delta_+\|_F^2 - \|\Delta_-\|_F^2,
\end{align*}
since $V_+\perp V_-$ (eigenspaces of a self-adjoint operator).
\end{proof}

\noindent The balanced eigenspace property $\dim(V_+)=\dim(V_-)$ is the HR-specific mechanism.
A learned perturbation can still place more of its energy in one eigenspace than in the other, even though the two eigenspaces have the same dimension. For independently learned cores, we assume that the trace-free perturbations are roughly balanced, so that $|X_{ij}|\ll\|\Delta_i\|_F\,\|\Delta_j\|_F$, and we test this assumption on the trained experts in \S\ref{sec: cross-term measurements}.
For random orthogonal views $\{Q_i\}$, the products $Q_jQ_i^\top$ are not skew-symmetric, so conjugation by $Q_jQ_i^\top$ is in general not an involution and has no balanced split into two eigenspaces.

When $\|D\|_2$ is small compared with $|\bar{\beta}|$, the isotropic term dominates and $\bar{\beta}I+D$ is well conditioned. In our trained adapters, however, $\|D\|_2$ exceeds $|\bar{\beta}|$, and the median condition number of $\bar{\beta}I+D$ is about $10^4$ for every view type we tested, comparable to the median of $2.7\times10^4$ for the frozen pretrained layers. Such large values are expected for an additive update, since the update does not need to act on every direction; a LoRA update, for example, has an infinite condition number. We therefore limit the conditioning result to mixtures of HR views (Prop.~\ref{prop:hr_mixing}).

\subsection{Measured cross-terms for the learned experts}
\label{sec: cross-term measurements}
Since the fine-tuning experts are linear and independently learned, we measure their interaction directly on the trained models.

\noindent \textbf{Identical-perturbation cross-term.} We first evaluate the normalized cross-term of Prop.~\ref{prop:cross_term}(iii), $\eta_{ij}=\langle\Delta_i,\mathcal{C}_{P_{ij}}(\Delta_i)\rangle_F/\|\Delta_i\|_F^2$, on the learned HR cores. We observe that $\eta_{ij}$ has a median $|\eta_{ij}|\le1.5\times10^{-3}$, while the identity map gives $\eta_{ij}=1$ for every pair, since $P_{ij}=I$ leaves $\Delta_i$ unchanged.

\noindent \textbf{Frobenius interaction.} Next, let $M_i=H_i^\top\Delta_iH_i$ and $c_{ij}=\langle M_i,M_j\rangle_F/(\|M_i\|_F\|M_j\|_F)$. For two matrices that point in independent random directions of the $(d^2-1)$-dimensional space of trace-free matrices, $\mathbb{E}[c_{ij}]=0$ and $\mathbb{E}[c_{ij}^2]=1/(d^2-1)$. The typical magnitude of $c_{ij}$ is then of order $1/d$, with a median of about $0.674/d\approx5.9\times10^{-4}$ at $d=1152$, whatever views the experts use. The normalized Frobenius inner product between the Jacobians of our trained experts is $0.0007\pm0.0003$ (\S\ref{sec:dpo}), close to this chance level and to the value of $0.00094$ for independently initialized experts. This measure therefore cannot tell the view types apart, which motivates the token-weighted measure below.

\noindent \textbf{Interaction on real tokens.} The Frobenius inner product weights all $d$ input directions equally, whereas real tokens are strongly anisotropic. The interaction that matters for the model weights the experts' maps by the token covariance $\Sigma_x=\mathbb{E}[xx^\top]$: $\mathbb{E}_x\langle E_ix,E_jx\rangle=\operatorname{tr}(E_i^\top E_j\Sigma_x)$. Here the views do separate. The \emph{Avg.\ Sim} column of Table~\ref{tab:hr_ablation} reports the mean cosine similarity between the outputs of two experts on real evaluation tokens for two backbones, two datasets and three seeds: it is about $0.003$ for HR views, about $0.006$ for the identity map and random sign flips, and about $0.009$ for random orthogonal views, with standard deviation below $0.0005$ in every cell. The interaction is therefore small for all learned experts, and smallest with HR views in all four settings.

\subsection{Independently learned cores}
\label{sec: pairwise separation}
Thm.~\ref{thm:anti_collapse} assumes that all experts share the same core. This is the worst case for collapse, because in a standard MoE, experts with identical parameters compute identical functions. In STODA, each expert learns its own core, so a natural question is whether one expert can learn a core that undoes its view transform and reproduces another expert. We answer this question for the tensor-train cores used in our fine-tuning experiments. Write $d=d_1d_2$ and let
$\mathcal{T}_2=\big\{\sum_{r=1}^{2} B_r\otimes C_r : B_r\in\mathbb{R}^{d_1\times d_1},\, C_r\in\mathbb{R}^{d_2\times d_2}\big\}$
be the set of two-factor tensor trains of bond dimension $2$. As noted in \S\ref{sec:expert_guarantees}, each routed expert has the form $E_i(x)=H_i^\top A_iH_ix$ with $A_i\in\mathcal{T}_2$.

\begin{proposition}[Pairwise separation of independently learned experts]
\label{prop:pairwise_sep}
Let $H_i,H_j$ be orthogonal, $A_i\in\mathcal{T}_2$, $E_i=H_i^\top A_iH_i$, and $R_{ij}=H_jH_i^\top$. Define
\begin{equation*}
\rho_{ij}=\frac{\operatorname{dist}_F\!\big(R_{ij}A_iR_{ij}^\top,\ \mathcal{T}_2\big)}{\|A_i\|_F}.
\end{equation*}
Then for every core $A_j\in\mathcal{T}_2$, the expert $E_j=H_j^\top A_jH_j$ satisfies
\begin{equation}
\|E_i-E_j\|_F\;\ge\;\rho_{ij}\,\|E_i\|_F .
\label{eq:pairwise_sep}
\end{equation}
Moreover, $\rho_{ij}^2=\sum_{k>2}\sigma_k^2\big/\sum_{k}\sigma_k^2$, where $\sigma_k$ are the singular values of the rearrangement $\mathcal{R}(R_{ij}A_iR_{ij}^\top)\in\mathbb{R}^{d_1^2\times d_2^2}$ of \citet{VanLoan1993}, so $\rho_{ij}$ is computed exactly by one SVD.
\end{proposition}

\begin{proof}
Since $H_j$ is orthogonal, the Frobenius norm is invariant under $X\mapsto H_jXH_j^\top$, so
$\|E_i-E_j\|_F=\|H_jH_i^\top A_iH_iH_j^\top-A_j\|_F=\|R_{ij}A_iR_{ij}^\top-A_j\|_F\ge\operatorname{dist}_F(R_{ij}A_iR_{ij}^\top,\mathcal{T}_2)$, because $A_j\in\mathcal{T}_2$. Also $\|E_i\|_F=\|A_i\|_F$, which gives (\ref{eq:pairwise_sep}).
The rearrangement $\mathcal{R}$ is a linear isometry that maps $B\otimes C$ to $\mathrm{vec}(B)\mathrm{vec}(C)^\top$, so $\mathcal{T}_2$ is mapped onto the matrices of rank at most $2$ \citep{VanLoan1993}. The distance to this set is given by the Eckart--Young theorem.
\end{proof}

Thm.~\ref{thm:anti_collapse} is the special case where $A_i=A_j$. The bound is zero in two cases.
Without views, $R_{ij}=I$ and two experts can be made identical. If the core were an unconstrained $d\times d$ matrix, the distance to the core class would be zero and the views would act only as a change of coordinates. The separation therefore comes from distinct views and a low bond dimension acting together.
Table~\ref{tab:pairwise_sep} reports $\rho_{ij}$ over all pairs of experts in the adapted layers of our trained PixArt-$\Sigma$ model (BarbieCore), together with the measured distance between the trained experts. For the median pair of routed experts, $\rho_{ij}=0.979$, so no core that expert $j$ can learn brings it closer to expert $i$ than $0.979\,\|E_i\|_F$. Random cores at initialization give a median of $0.977$, which shows that training preserves this separation. The median measured distance between trained experts is $1.414\,\|E_i\|_F$, the distance between two maps of equal norm that are orthogonal in the Frobenius inner product.

\begin{table}[tb!]
\centering
\small
\caption{Pairwise separation of trained experts (PixArt-$\Sigma$, BarbieCore), over all expert pairs in the adapted layers.}
\label{tab:pairwise_sep}
\begin{tabular}{lcc}
\toprule
\textbf{Quantity} & \textbf{Mean} & \textbf{Median} \\
\midrule
$\rho_{ij}$, routed vs.\ routed & $0.941$ & $0.979$ \\
$\rho_{ij}$, routed vs.\ shared & $0.902$ & $0.933$ \\
Measured $\|E_i-E_j\|_F/\|E_i\|_F$ & $1.556$ & $1.414$ \\
\bottomrule
\end{tabular}
\end{table}

Table \ref{tab:theory_summary} summarizes our theoretical results and the regimes they apply to.

\begin{figure}[tb!]
    \centering
    \includegraphics[width=\linewidth]{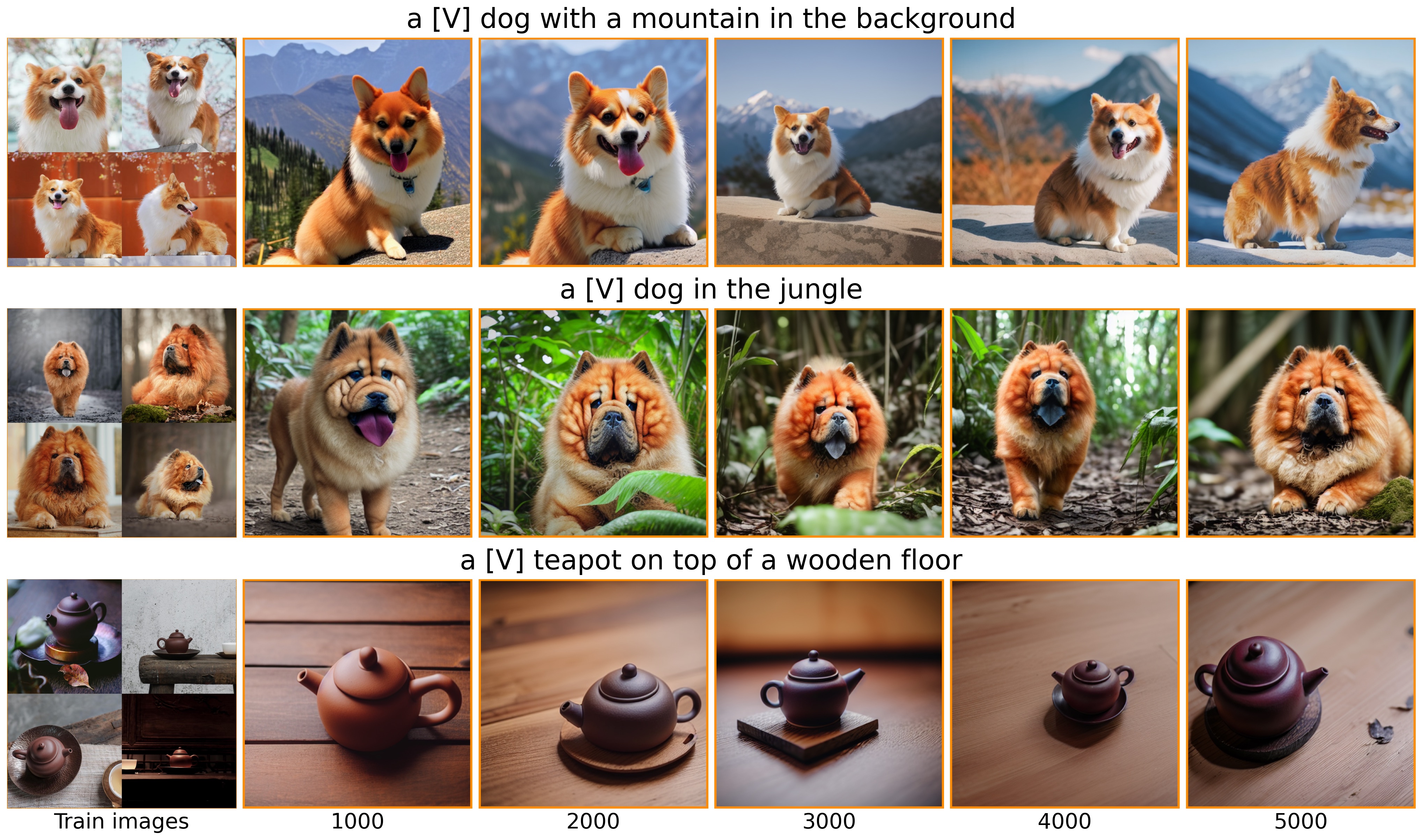}
    \caption{Training stability of STODA. STODA maintains consistent subject features and prompt adherence over extended training horizons without learning rate annealing.}
    \label{fig: training stability}
\end{figure}

\section{Algorithms for STODA Adapter and Expert}
\label{sec: Algorithms for STODA Adapter and Expert}
The algorithms for the full STODA adapter module and the individual experts are presented in Alg. \ref{alg:full adapter algo} and Alg. \ref{alg:Expert algo}, respectively.

\section{Hardware-Aligned Dimensionality and Arbitrary Dimensions}
\label{sec: Hardware-Aligned Dimensionality and Arbitrary Dimensions}
As noted in Section \ref{sec:architecture}, the Radon-Hurwitz number $\rho(d)$ dictates the maximum size of an orthogonal tangent frame on $S^{d-1}$. While $\rho(d)$ theoretically restricts the number of orthogonal generators for odd or prime dimensions, this constraint aligns well with modern hardware properties. Foundation models universally employ hidden dimensions that are highly composite—typically multiples of 64 or 128—to maximize Tensor Core utilization and ensure memory coalescing during dense GEMM operations. Because these dimensions are inherently divisible by large powers of 2, they natively yield high Radon-Hurwitz numbers without any architectural modifications.

For the exceedingly rare case of an arbitrary or odd dimension, STODA applies trivial zero-padding to reach the nearest hardware-optimal power of 2 before the view transform and then truncating the output afterward. This technique is commonly used in efficient sequence transformations \citep{Dao_Fast_Hadamard_Transform_2024} and ensures the algebraic structure is preserved with negligible computational overhead.

\section{Does the HR structure matter?}
\label{ref:does the hr structure matter}
\begin{table}[tb!]
\centering
\setlength{\tabcolsep}{4pt}
{\footnotesize
\caption{\footnotesize Ablation on the expert view transform, mean $\pm$ std over three seeds. HR views give the best FID in all four settings and the lowest expert similarity.}
\label{tab:hr_ablation}
\begin{tabular}{llccc}
\toprule
\textbf{Setting} & \textbf{Transformation} & \textbf{FID}$\downarrow$ & \textbf{CLIP}$\uparrow$ & \textbf{Avg.\ Sim}$\downarrow$ \\
\midrule
\multirow{4}{*}{\makecell[l]{BarbieCore,\\ PixArt-$\Sigma$}}
& Random orthogonal & $171.46\pm1.18$ & $29.67\pm0.23$ & $0.0091\pm0.00016$ \\
& Random sign flips & $173.33\pm1.23$ & $30.04\pm0.13$ & $0.0057\pm0.00010$ \\
& Identity & $173.50\pm1.08$ & $\mathbf{30.15}\pm0.11$ & $0.0059\pm0.00021$ \\
& \cellcolor{Gray}HR (STODA) & \cellcolor{Gray}$\mathbf{169.15}\pm1.14$ & \cellcolor{Gray}$30.01\pm0.16$ & \cellcolor{Gray}$\mathbf{0.0033}\pm0.00042$ \\
\midrule
\multirow{4}{*}{\makecell[l]{BarbieCore,\\ SANA}}
& Random orthogonal & $183.56\pm0.99$ & $31.81\pm0.09$ & $0.0087\pm0.00019$ \\
& Random sign flips & $188.21\pm1.20$ & $\mathbf{32.03}\pm0.12$ & $0.0056\pm0.00010$ \\
& Identity & $188.03\pm1.31$ & $31.97\pm0.14$ & $0.0060\pm0.00022$ \\
& \cellcolor{Gray}HR (STODA) & \cellcolor{Gray}$\mathbf{180.98}\pm1.25$ & \cellcolor{Gray}$31.91\pm0.06$ & \cellcolor{Gray}$\mathbf{0.0031}\pm0.00030$ \\
\midrule
\multirow{4}{*}{\makecell[l]{Cyberpunk,\\ PixArt-$\Sigma$}}
& Random orthogonal & $115.57\pm0.53$ & $28.71\pm0.15$ & $0.0088\pm0.00020$ \\
& Random sign flips & $121.54\pm0.92$ & $28.83\pm0.11$ & $0.0056\pm0.00015$ \\
& Identity & $121.67\pm0.94$ & $28.85\pm0.12$ & $0.0059\pm0.00020$ \\
& \cellcolor{Gray}HR (STODA) & \cellcolor{Gray}$\mathbf{112.87}\pm1.23$ & \cellcolor{Gray}$\mathbf{29.06}\pm0.09$ & \cellcolor{Gray}$\mathbf{0.0033}\pm0.00039$ \\
\midrule
\multirow{4}{*}{\makecell[l]{Cyberpunk,\\ SANA}}
& Random orthogonal & $125.15\pm0.44$ & $29.55\pm0.26$ & $0.0090\pm0.00018$ \\
& Random sign flips & $126.48\pm0.74$ & $29.54\pm0.16$ & $0.0057\pm0.00011$ \\
& Identity & $126.35\pm0.80$ & $29.47\pm0.14$ & $0.0056\pm0.00014$ \\
& \cellcolor{Gray}HR (STODA) & \cellcolor{Gray}$\mathbf{124.20}\pm0.50$ & \cellcolor{Gray}$\mathbf{29.62}\pm0.21$ & \cellcolor{Gray}$\mathbf{0.0032}\pm0.00035$ \\
\bottomrule
\end{tabular}
}
\end{table}

\begin{table}[tb!]
\centering
\setlength{\tabcolsep}{5pt}
{\footnotesize
\caption{\footnotesize Incremental construction of STODA (single runs). Placing tensor-train cores in an MoE without views loses quality; HR views recover the quality of the dense tensor train at about half the active parameters.}
\label{tab:incremental}
\begin{tabular}{lccc}
\toprule
\textbf{Method} & \textbf{\makecell{Active / Total\\ params (M)}} & \textbf{\makecell{FID$\downarrow$ (PixArt-$\Sigma$,\\ BarbieCore)}} & \textbf{\makecell{FID$\downarrow$ (SANA,\\ Expedition)}} \\
\midrule
LoRA & $10.3/10.3$ & $180.4$ & $145.5$ \\
Single TT expert, no MoE & $10.3/10.3$ & $171.3$ & $140.3$ \\
TT-MoE, identity views & $5.7/10.3$ & $173.8$ & $141.2$ \\
\cellcolor{Gray}TT-MoE, HR views (STODA) & \cellcolor{Gray}$5.7/10.3$ & \cellcolor{Gray}$\mathbf{170.3}$ & \cellcolor{Gray}$\mathbf{139.1}$ \\
\bottomrule
\end{tabular}
}
\end{table}

To isolate the contribution of the HR family, we replace the HR view transforms with dense random orthogonal matrices, random sign flips, or the identity map (an unconstrained MoE) and keep every other component fixed. We run each variant on PixArt-$\Sigma$ and SANA with the BarbieCore and Cyberpunk datasets, using three seeds per setting.
We measure functional specialization alongside generation quality by computing the mean off-diagonal cosine similarity between expert outputs.
Table~\ref{tab:hr_ablation} shows that HR views yield both the lowest expert overlap and the best FID.
In all four settings, we observe that HR views lower the FID by $2.2$ to $8.8$ relative to the identity map and random sign flips, which is well above the seed variation. The gain over dense random orthogonal views is smaller, between $0.95$ and $2.70$ FID with HR views performing better than random orthogonal views in all four settings. A smaller gap is expected here, because random orthogonal views also give each expert a different view of the token. 
The two view types differ mainly in cost. An HR view is a signed permutation, so applying it requires no multiplications and takes $\mathcal{O}(d\log d)$ time (\S\ref{sec: hr vs random orthogonal matrix, computational time}). A dense orthogonal view on the other hand costs $\mathcal{O}(d^2)$ per token. On an A100 GPU, an adapter with HR views has $3.5\times$ the throughput of the same adapter with random orthogonal views ($7.7\pm0.3$K vs.\ $2.2\pm0.1$K tokens/ms).
We also observe that the expert similarities are small for every variant, but their ordering is the same in every setting and seed, and the gaps between view types are many times the seed standard deviation. HR views give about half the similarity of the identity map.

\textbf{Incremental construction.} Table~\ref{tab:incremental} builds STODA one component at a time on two backbone--dataset pairs. A single tensor train already improves on LoRA because it can represent high-rank updates, so part of the gain of STODA over LoRA comes from the tensor-train core. Splitting the same parameter budget into an MoE of tensor trains with identity views raises the FID, because every expert then sees the same view of the token. With HR views, the sparse MoE recovers this loss and matches the dense tensor train with about half the active parameters ($5.7$M instead of $10.3$M).

\begin{algorithm}[tb!]
{
\begin{algorithmic}
\REQUIRE Input $x$, principal expert $E_0$, residual experts $\{ E_i\}_{i=1}^{N}$, router $G$, pretrained weights $W$, sparsity $k$
\STATE 1: Pretrained layer output $y_0=Wx$
\STATE 2: Principal expert output $e_0 = E_0 (x)$
\STATE 3: Gate logits $\hat{g} = G(x)$
\STATE 4: Top-$k$ selection $\mathcal{S} = \textsc{TopK}(\hat{g},\, k)$
\STATE 5: Normalized gate weights $g_i = \dfrac{\exp(\hat{g}_i)}{\sum_{j \in \mathcal{S}} \exp(\hat{g}_j)}, \quad \forall i \in \mathcal{S}$
\STATE 6: Sparse residual output $y_{\Delta} = e_0 + \sum_{i \in \mathcal{S}} g_i\, E_i(x)$
\STATE 7: Layer output $y = y_0 + y_{\Delta}$
\RETURN $y$
\end{algorithmic}
}
\caption{STODA}
\label{alg:full adapter algo}
\end{algorithm}

\begin{algorithm}[tb!]
{
\begin{algorithmic}
\REQUIRE Input $x$, HR matrix $H$, tensor trains $\{ tt_i \}_{i=1}^{T}$
\STATE 1: Rotate input, $h = Hx$
\STATE 2: For $tt_i$ in $\{ tt_i \}_{i=1}^{T}$: 
\STATE \qquad $h = tt_i(h)$
\STATE 3: Undo the rotation, $y=H^Th$
\RETURN $y$
\end{algorithmic}
}
\caption{STODA Expert}
\label{alg:Expert algo}
\end{algorithm}

\section{Seeded Comparison with LoRA and FlyLoRA}
\label{sec: seeded baselines}
To check that the improvements in Table~\ref{tab:styles fine tuning} are not due to run-to-run variation, we compare STODA with LoRA and the strongest MoE-PEFT baseline, FlyLoRA, on three backbones and three style datasets with three seeds each (Table~\ref{tab:seeded_baselines}). STODA achieves the best FID in all nine settings. On CLIP, STODA is the highest in five of the nine settings and within $0.5$ of the best method in the others.

\begin{table}[tb!]
\centering
\setlength{\tabcolsep}{3pt}
{\footnotesize
\caption{\footnotesize Style fine-tuning with three seeds (mean $\pm$ std).}
\label{tab:seeded_baselines}
\resizebox{\linewidth}{!}{%
\begin{tabular}{llcccccc}
\toprule
\textbf{Model} & \textbf{Dataset} & \textbf{LoRA FID}$\downarrow$ & \textbf{FlyLoRA FID}$\downarrow$ & \textbf{STODA FID}$\downarrow$ & \textbf{LoRA CLIP}$\uparrow$ & \textbf{FlyLoRA CLIP}$\uparrow$ & \textbf{STODA CLIP}$\uparrow$ \\
\midrule
PixArt-$\Sigma$ & Barbie & $179.76\pm2.43$ & $173.61\pm1.76$ & $\mathbf{169.15}\pm1.14$ & $\mathbf{30.20}\pm0.05$ & $29.93\pm0.09$ & $30.01\pm0.06$ \\
PixArt-$\Sigma$ & Cyberpunk & $120.42\pm1.25$ & $121.25\pm1.15$ & $\mathbf{112.87}\pm1.23$ & $28.57\pm0.08$ & $28.73\pm0.09$ & $\mathbf{29.06}\pm0.09$ \\
PixArt-$\Sigma$ & ElementFire & $148.54\pm1.31$ & $155.76\pm1.55$ & $\mathbf{130.67}\pm2.52$ & $26.66\pm0.05$ & $\mathbf{26.85}\pm0.14$ & $26.76\pm0.08$ \\
SANA & Barbie & $190.34\pm2.01$ & $187.62\pm1.61$ & $\mathbf{180.98}\pm1.25$ & $31.96\pm0.04$ & $31.51\pm0.12$ & $\mathbf{31.97}\pm0.06$ \\
SANA & Cyberpunk & $127.50\pm0.21$ & $126.37\pm1.72$ & $\mathbf{124.20}\pm0.50$ & $29.52\pm0.06$ & $29.26\pm0.12$ & $\mathbf{29.62}\pm0.21$ \\
SANA & ElementFire & $129.87\pm0.91$ & $132.40\pm0.84$ & $\mathbf{128.09}\pm0.37$ & $26.70\pm0.08$ & $\mathbf{27.12}\pm0.02$ & $26.63\pm0.05$ \\
Nitro-T & Barbie & $254.83\pm0.79$ & $254.26\pm0.95$ & $\mathbf{253.38}\pm0.24$ & $26.14\pm0.11$ & $26.23\pm0.07$ & $\mathbf{26.88}\pm0.10$ \\
Nitro-T & Cyberpunk & $201.37\pm0.45$ & $199.91\pm0.45$ & $\mathbf{197.04}\pm0.54$ & $25.55\pm0.12$ & $25.88\pm0.06$ & $\mathbf{25.94}\pm0.06$ \\
Nitro-T & ElementFire & $247.78\pm2.08$ & $248.09\pm1.68$ & $\mathbf{240.64}\pm0.99$ & $24.33\pm0.20$ & $\mathbf{24.59}\pm0.08$ & $24.29\pm0.09$ \\
\bottomrule
\end{tabular}}
}
\end{table}

\section{Comparison with Orthogonality-Based MoE-PEFT}
\label{sec: omoe}
OMoE~\citep{feng2025omoe}, MoORE~\citep{yuan2025moore}, and D$^2$MoRA~\citep{zuo2026d2mora} use orthogonality to make experts diverse. OMoE applies it to the expert outputs, MoORE to the initialization of the experts, and D$^2$MoRA to the training loss. STODA instead applies it to the input of each expert, so that every core operates in its own rotated coordinate frame.

\textbf{OMoE} applies Gram--Schmidt to the selected experts' outputs for every token. The layer outputs are then orthogonal, but the procedure runs at inference and handles the selected experts one at a time. In \citet{feng2025omoe}, they show that top-2 OMoE is about $15\%$ slower than MixLoRA. Their ablation also shows that accuracy drops as experts are added under soft routing, and that top-2 routing gives only a small gain. On the other hand, in STODA, each expert applies its own fixed view to the token (Prop.~\ref{prop:orthogonal_views}). The view is a signed permutation that needs no multiplications, and the experts apply their views independently of each other, so the cost does not grow with the number of selected experts.
\textbf{MoORE} splits the pretrained weight into rank-one experts with an SVD and uses a low-rank, hybrid router to reweight its singular components. The orthogonal rotation that MoORE applies to the input basis is shared by all experts, so it does not make them more diverse. The output of the adapter also stays within the range of the pretrained weight.
\textbf{D$^2$MoRA} adds a regularizer that pushes the flattened low-rank factors of different experts toward orthogonality. The adds an extra hyperparameter, and \citet{zuo2026d2mora} show that setting it too high lowers accuracy. In STODA, the fixed views provide the diversity, so there is no such weight to tune.

Table~\ref{tab:omoe} compares OMoE and STODA on three backbones and three style datasets. STODA has a lower FID in all nine settings with margins from $1.9$ to $32.8$, and a higher CLIP score in five of the nine. The margins on PixArt-$\Sigma$ and SANA are well beyond STODA's FID seed standard deviation (about $1.2$, Table~\ref{tab:hr_ablation}); on Nitro-T, the difference is smaller, with STODA performing better than OMoE on all three datasets.

\begin{table}[tb!]
\centering
\setlength{\tabcolsep}{5pt}
{\footnotesize
\caption{\footnotesize Comparison with OMoE on style fine-tuning.}
\label{tab:omoe}
\begin{tabular}{llcccc}
\toprule
\textbf{Model} & \textbf{Dataset} & \textbf{OMoE FID}$\downarrow$ & \textbf{STODA FID}$\downarrow$ & \textbf{OMoE CLIP}$\uparrow$ & \textbf{STODA CLIP}$\uparrow$ \\
\midrule
PixArt-$\Sigma$ & Barbie & $180.2$ & $\mathbf{170.3}$ & $\mathbf{30.2}$ & $29.6$ \\
PixArt-$\Sigma$ & Cyberpunk & $121.2$ & $\mathbf{111.9}$ & $28.6$ & $\mathbf{29.1}$ \\
PixArt-$\Sigma$ & ElementFire & $164.4$ & $\mathbf{131.6}$ & $26.7$ & $\mathbf{27.0}$ \\
SANA & Barbie & $188.6$ & $\mathbf{183.4}$ & $\mathbf{32.3}$ & $32.0$ \\
SANA & Cyberpunk & $127.6$ & $\mathbf{124.1}$ & $29.3$ & $\mathbf{29.5}$ \\
SANA & ElementFire & $132.5$ & $\mathbf{128.0}$ & $\mathbf{27.2}$ & $26.6$ \\
Nitro-T & Barbie & $255.0$ & $\mathbf{253.1}$ & $26.1$ & $\mathbf{27.0}$ \\
Nitro-T & Cyberpunk & $202.8$ & $\mathbf{197.8}$ & $25.7$ & $\mathbf{26.0}$ \\
Nitro-T & ElementFire & $243.3$ & $\mathbf{240.9}$ & $\mathbf{25.1}$ & $24.3$ \\
\bottomrule
\end{tabular}
}
\end{table}

\section{Training Stability}
\label{sec: training stability}
\begin{wrapfigure}{r}{0.4\textwidth}
    \centering
    \vspace{-18pt}
    \includegraphics[trim=10pt 2pt 1pt 2pt, clip, width=\linewidth]{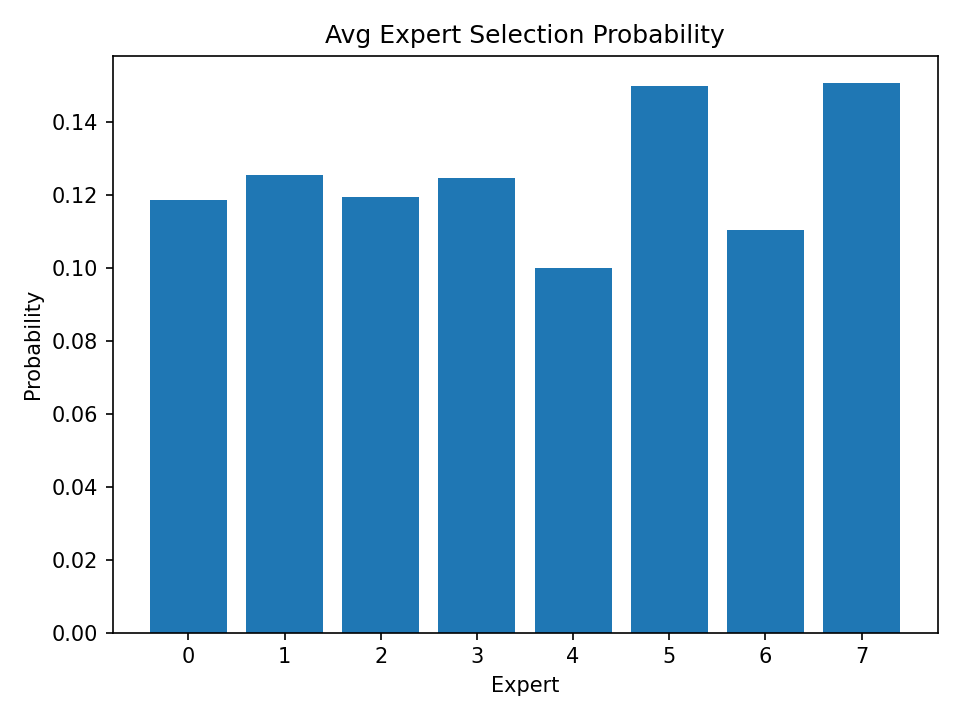}
    \caption{\footnotesize Expert selection probability across routed experts, showing near-uniform utilization (no auxiliary balancing losses!).}
    \vspace{-20pt}
    \label{fig:expert selection probability}
\end{wrapfigure}

In this experiment, we evaluate the stability and convergence behavior of STODA during fine-tuning. For this, we use a constant learning rate of 1e-4 throughout training, without annealing, and train for longer. We choose a few subjects from the DreamBooth dataset and observe the generated images as training progresses. Figure \ref{fig: training stability} shows these generated images at 1000-step intervals from 1000 to 5000 steps. STODA demonstrates rapid capture of the subject's identity within 1000 steps and remains consistent throughout training. The structural features of the subject and the semantic integration of the background information from the prompt remain well preserved. We did not observe catastrophic overfitting or texture burning over this horizon.

\begin{figure}[tb!]
    \centering
    \begin{subfigure}[b]{0.47\textwidth}
        \centering
        \includegraphics[width=0.7\textwidth]{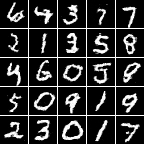}
        \caption{{\footnotesize Generated images by the HR-MoE model}}
        \label{fig:mnist moe}
    \end{subfigure}
    \hfill %
    \begin{subfigure}[b]{0.47\textwidth}
        \centering
        \includegraphics[width=0.7\textwidth]{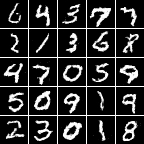}
        \caption{{\footnotesize Generated images by the dense DiT model}}
        \label{fig:mnist dense}
    \end{subfigure}
    
    \caption{Images generated by the DiT models trained on MNIST. (a) the HR-MoE model uses an MoE architecture with HR based experts, (b) the dense model uses the same depth and hidden dimensions as the HR-MoE model, but with a dense MLP.}
    \label{fig: mnist images}
\end{figure}

\section{Applying HR-Experts to DiT Pre-Training}
\label{sec: Applying STODA to Diffusion Pre-Training}
In this experiment, we investigate whether the HR-based expert design is effective for pre-training Diffusion Transformers \citep{peebles2023scalablediffusionmodelstransformers}.
This study gives a first feasibility check of the HR views-based MoE design outside fine-tuning. Unlike in our fine-tuning experiments, each expert core here is a nonlinear MLP.
To evaluate the design, we pre-train a model to generate images using the MNIST dataset \citep{lecun1998mnist}.
The architecture consists of a four-layer Diffusion Transformer with a hidden size of 64 and a patch size of 4. We train the model for 20,000 steps using a batch size of 32 and a learning rate of $1\times 10^{-3}$.

To integrate our method, we replace the standard dense MLP layers with HR-based MoE layers, configuring each expert with a hidden dimension of 64. This setup results in a total parameter count of 384K, of which 284K are active during each forward pass.

\begin{figure}[tb!]
    \centering
    \includegraphics[width=\linewidth]{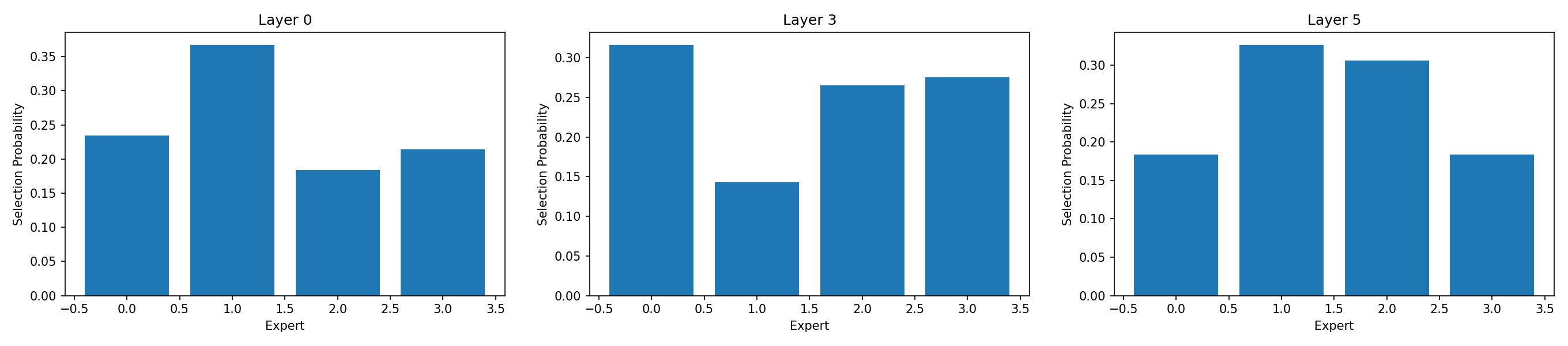}
    \caption{The expert selection probabilities at three different layers in a DiT trained on MNIST. We can see that each expert is selected close to a uniform distribution, and there is no expert collapse.}
    \label{fig: mnist router prob}
\end{figure}

During training, we use a total of four experts and apply a top-2 routing strategy for each token. Figure \ref{fig: mnist router prob} illustrates the routing probabilities for each expert. We can observe that the expert selection probabilities across three randomly selected layers demonstrate that the experts are routed close to a uniform distribution without any expert collapse. Finally, Figure \ref{fig:mnist moe} displays the generated images at the end of the pre-training phase, confirming the viability of our approach for pre-training Diffusion Transformers. For comparison, we show the images generated by a dense DiT model with the same depth and the hidden dimension in figure \ref{fig:mnist dense}. The dense DiT model has a total parameter count of 483K parameters. Figure \ref{fig: mnist images} shows that the generated quality of the HR-MoE model is quite similar to the dense model even at a lower parameter count.

\section{Quantitative Evaluation of DPO Alignment}
\label{sec: dpo quantitative}
Here we score the PixArt-$\Sigma$ generations with four human-preference metrics: ImageReward \citep{xu2023imagereward}, the LAION aesthetic predictor v2 \citep{schuhmann2022aesthetic}, PickScore \citep{kirstain2023pickapic} and HPSv2 \citep{wu2023hpsv2}.
Table~\ref{tab:dpo_quant} reports the results. STODA ranks first on ImageReward, PickScore and HPSv2, and is within $0.007$ of the best aesthetic score. The clearest margin is on ImageReward ($+0.018$ over LoRA, $+0.010$ over OFT); the PickScore and HPSv2 gaps are narrower. We used the same parameter ratios as the style transfer experiment. STODA obtains these scores with fewer active parameters than either baseline.

\begin{table}[!ht]
\centering
\setlength{\tabcolsep}{6pt}
{\footnotesize
\caption{\footnotesize Automatic human-preference metrics for DPO-aligned generation (PixArt-$\Sigma$, Pick-a-Pic). Higher is better for all four metrics.}
\label{tab:dpo_quant}
\begin{tabular}{lcccc}
\toprule
\textbf{Method} & \textbf{ImageReward}$\uparrow$ & \textbf{Aesthetic-v2}$\uparrow$ & \textbf{PickScore}$\uparrow$ & \textbf{HPSv2}$\uparrow$ \\
\midrule
LoRA & $0.9734$ & $\textbf{5.7972}$ & $22.4030$ & $0.2934$ \\
OFT  & $0.9820$ & $5.7349$ & $22.3496$ & $0.2932$ \\
\cellcolor{Gray}STODA & \cellcolor{Gray}$\textbf{0.9915}$ & \cellcolor{Gray}$5.7905$ & \cellcolor{Gray}$\textbf{22.4102}$ & \cellcolor{Gray}$\textbf{0.2950}$ \\
\bottomrule
\end{tabular}
}
\end{table}

\section{Application to Language Models}
\label{sec: llm}
Table~\ref{tab:llm} reports the full benchmark breakdown for the instruction-tuning experiment described in the main text. STODA obtains the best average score and the best result on seven of the eight benchmarks. 

\begin{table}[!ht]
\centering
\setlength{\tabcolsep}{3pt}
{\footnotesize
\caption{\footnotesize Instruction tuning Qwen-3 4B on Alpaca, evaluated with the LM Evaluation Harness. STODA uses one shared and four routed experts with top-1 routing.}
\label{tab:llm}
\begin{tabular}{lcccccccccc}
\toprule
\textbf{Method} & \textbf{\makecell{Active /\\ Total}} & \textbf{ARC-c} & \textbf{ARC-e} & \textbf{BoolQ} & \textbf{HellaSwag} & \textbf{OBQA} & \textbf{PIQA} & \textbf{RTE} & \textbf{WinoG.} & \textbf{Avg} \\
\midrule
Pretrained & -- & $54.01$ & $78.58$ & $\textbf{85.11}$ & $68.42$ & $40.00$ & $74.92$ & $75.81$ & $66.06$ & $67.86$ \\
LoRA ($r{=}16$) & $5.9$/$5.9$M & $54.35$ & $80.05$ & $84.89$ & $68.37$ & $40.40$ & $76.22$ & $76.53$ & $66.61$ & $68.43$ \\
OFT (block $64$) & $5.8$/$5.8$M & $54.18$ & $79.76$ & $85.05$ & $68.68$ & $40.60$ & $76.33$ & $76.17$ & $66.69$ & $68.43$ \\
\cellcolor{Gray}STODA & \cellcolor{Gray}$2.2$/$4.3$M & \cellcolor{Gray}$\textbf{55.80}$ & \cellcolor{Gray}$\textbf{82.20}$ & \cellcolor{Gray}$83.82$ & \cellcolor{Gray}$\textbf{70.92}$ & \cellcolor{Gray}$\textbf{41.60}$ & \cellcolor{Gray}$\textbf{76.88}$ & \cellcolor{Gray}$\textbf{77.98}$ & \cellcolor{Gray}$\textbf{67.32}$ & \cellcolor{Gray}$\textbf{69.57}$ \\
\bottomrule
\end{tabular}
}
\end{table}

\section{Matched-Parameter Comparison with LoRA}
\label{sec: matched params}

\begin{wrapfigure}{r}{0.5\textwidth}
    \centering
    \vspace{-20pt}
    \includegraphics[width=\linewidth]{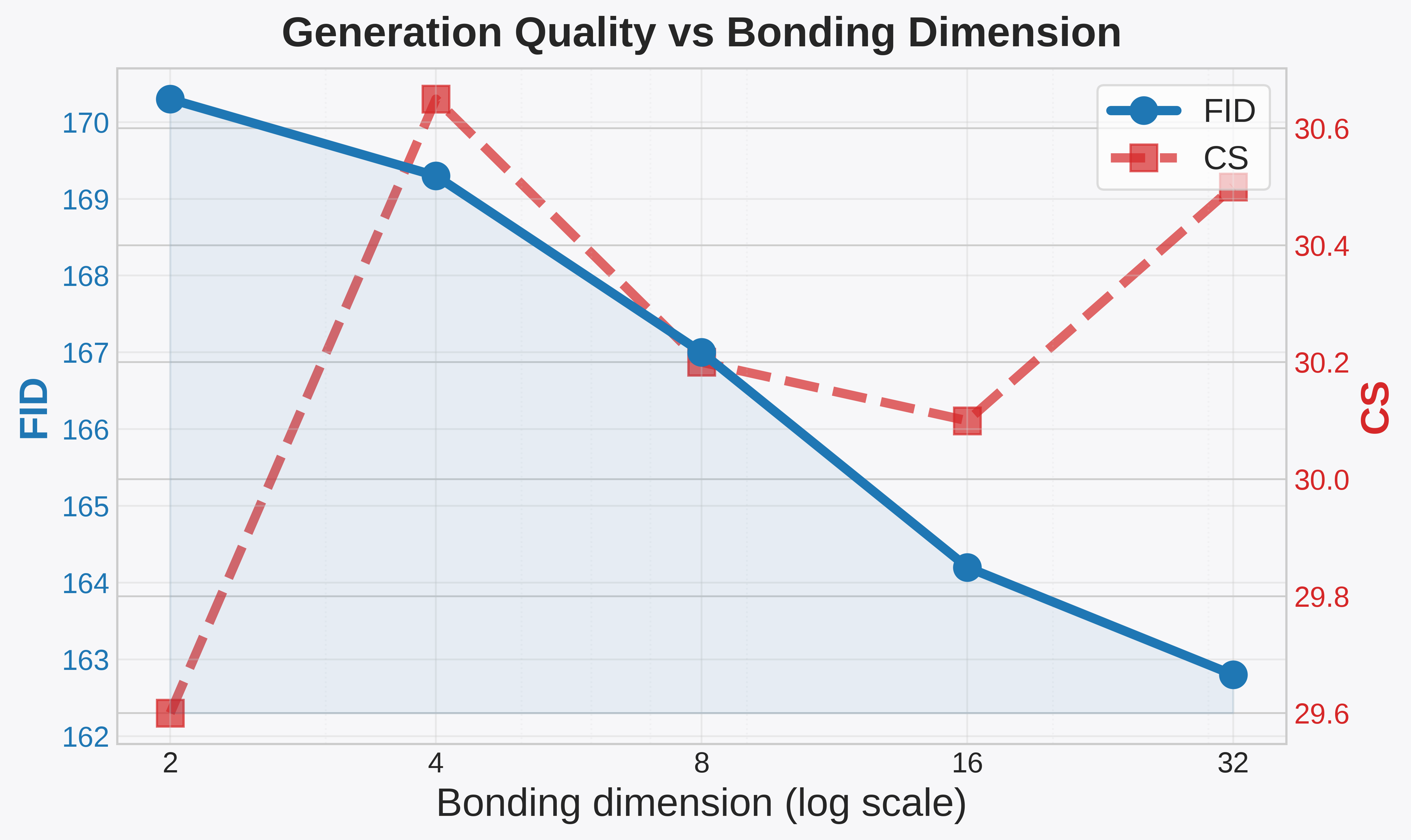}
    \caption{\footnotesize Performance of STODA as a function of bonding dimension. We see a consistent improvement in FID score as the bonding dimension increases and an overall improvement in CLIP score compared to the bonding dimension of 2.}
    \label{fig: perf vs bd}
    \vspace{-10pt}
\end{wrapfigure}

A rank-$r$ LoRA update satisfies $\mathrm{rank}(\Delta W)\le r$, whereas a Tensor-Train parameterization constrains tensor-network ranks rather than the matrix rank of the represented operator, so a compact TT core need not correspond to a low-matrix-rank update. To test whether this matters at equal budget, we fine-tune PixArt-$\Sigma$ on BarbieCore with LoRA at ranks $20$, $32$ and $64$, and STODA at bond dimensions chosen to match the same trainable-parameter counts. STODA is better at all three budgets, and the margin widens from $9.1$ to $16.9$ FID as the budget grows, i.e.\ the advantage is present at the level of the individual expert parameterization and is not solely a product of the multi-expert construction.

\begin{table}[!ht]
\centering
\setlength{\tabcolsep}{5pt}
{\footnotesize
\caption{\footnotesize Matched trainable-parameter comparison (PixArt-$\Sigma$, BarbieCore).}
\label{tab:matched_params}
\begin{tabular}{ccccccc}
\toprule
\textbf{\makecell{Trainable\\ params}} & \textbf{\makecell{Rank /\\ bond dim}} & \textbf{LoRA FID}$\downarrow$ & \textbf{LoRA CLIP}$\uparrow$ & \textbf{STODA FID}$\downarrow$ & \textbf{STODA CLIP}$\uparrow$ & \textbf{\makecell{FID\\ gap}} \\
\midrule
$10.3$M & $20$ & $180.4$ & $\textbf{30.2}$ & $171.3$ & $29.9$ & $9.1$ \\
$16.5$M & $32$ & $178.1$ & $\textbf{30.2}$ & $164.6$ & $29.8$ & $13.5$ \\
$33.0$M & $64$ & $177.1$ & $30.1$ & $\textbf{160.2}$ & $29.8$ & $\textbf{16.9}$ \\
\bottomrule
\end{tabular}
}
\end{table}

\section{Sensitivity to Seeds, Expert Count and Router Initialization}
\label{sec: sensitivity}
All runs in this section fine-tune PixArt-$\Sigma$ on BarbieCore with the settings of the main paper. Across five random seeds, which reshuffle both the HR view assignment and the router initialization, STODA attains CLIP $29.95 \pm 0.21$ and FID $169.29 \pm 1.32$; performance is therefore not sensitive to which HR generator a given expert receives. Table~\ref{tab:num_experts} varies the number of routed experts: FID improves monotonically as experts are added, at the cost of a larger stored adapter. Table~\ref{tab:router_init} varies the router initialization, where a Gaussian scheme with a small scale is slightly better than the default. Sensitivity to the tensor-train bond dimension is reported separately in \S\ref{sec: Performance vs Bonding Dimension}. The non-monotonic behavior of the CLIP score is a direct result of the style dominance effect caused by the increased capacity of the adapter.

\begin{table}[!ht]
\centering
\begin{minipage}{0.47\textwidth}
\centering
\setlength{\tabcolsep}{5pt}
{\footnotesize
\caption{\footnotesize Number of routed experts.}
\label{tab:num_experts}
\begin{tabular}{cccc}
\toprule
\textbf{\makecell{Routed\\ experts}} & \textbf{CLIP}$\uparrow$ & \textbf{FID}$\downarrow$ & \textbf{\makecell{Adapter\\ size}} \\
\midrule
$7$  & $\textbf{29.6}$ & $170.3$ & $46$ MB \\
$12$ & $29.2$ & $164.5$ & $67$ MB \\
$15$ & $29.3$ & $\textbf{153.4}$ & $83$ MB \\
\bottomrule
\end{tabular}
}
\end{minipage}\hfill
\begin{minipage}{0.47\textwidth}
\centering
\setlength{\tabcolsep}{5pt}
{\footnotesize
\caption{\footnotesize Router initialization.}
\label{tab:router_init}
\begin{tabular}{ccc}
\toprule
\textbf{Initialization} & \textbf{CLIP}$\uparrow$ & \textbf{FID}$\downarrow$ \\
\midrule
Default (baseline)      & $29.6$ & $170.3$ \\
Gaussian $s{=}0.1$      & $\textbf{30.0}$ & $\textbf{168.5}$ \\
Gaussian $s{=}0.6$      & $29.7$ & $168.6$ \\
Orthogonal $s{=}0.1$    & $29.8$ & $169.1$ \\
\bottomrule
\end{tabular}
}
\end{minipage}
\end{table}

\section{Performance vs Bonding Dimension}
\label{sec: Performance vs Bonding Dimension}

In this experiment, we study the impact of bonding dimension on the performance of STODA. 
Bonding dimension differentiates Tensor Trains from the Kronecker product by allowing information flow between the tensor cores. 
To evaluate the effect, we fine-tune the PixArt-$\Sigma$ model on the BarbieCore style and measure the FID and the CLIP score of the generated images. 

Figure \ref{fig: perf vs bd} shows the performance of STODA as a function of bonding dimension ranging from 2 to 32. 
We see that the FID score consistently improves as we increase the bonding dimension, showing that the model can use the additional expressivity to align the generated image distribution more closely with the target style. 
While the CLIP score exhibits some fluctuation, it shows a clear overall improvement compared to the baseline score of 29.60 at a dimension of 2. This demonstrates that increasing the bonding dimension enhances prompt-image alignment alongside the gains in distributional fidelity.

\section{HR vs Random Orthogonal Transform Time}
\label{sec: hr vs random orthogonal matrix, computational time}

\begin{wraptable}{r}{0.29\textwidth}
\centering
\setlength{\tabcolsep}{0.8pt}
\vspace{-10pt}
{\footnotesize
\caption{{\footnotesize Dataset sizes of different style datasets.}}
\label{tab: style dataset sizes}
\begin{tabular}{lc}
\toprule
\textbf{Dataset} & \textbf{\#images} \\
\midrule
BarbieCore & 316 \\
Cyberpunk & 440 \\
ElementFire & 156 \\
Expedition & 396 \\
Hornify & 236 \\
\bottomrule
\end{tabular}
}
\vspace{-10pt}
\end{wraptable}

\begin{figure}
    \centering
    \includegraphics[width=\linewidth]{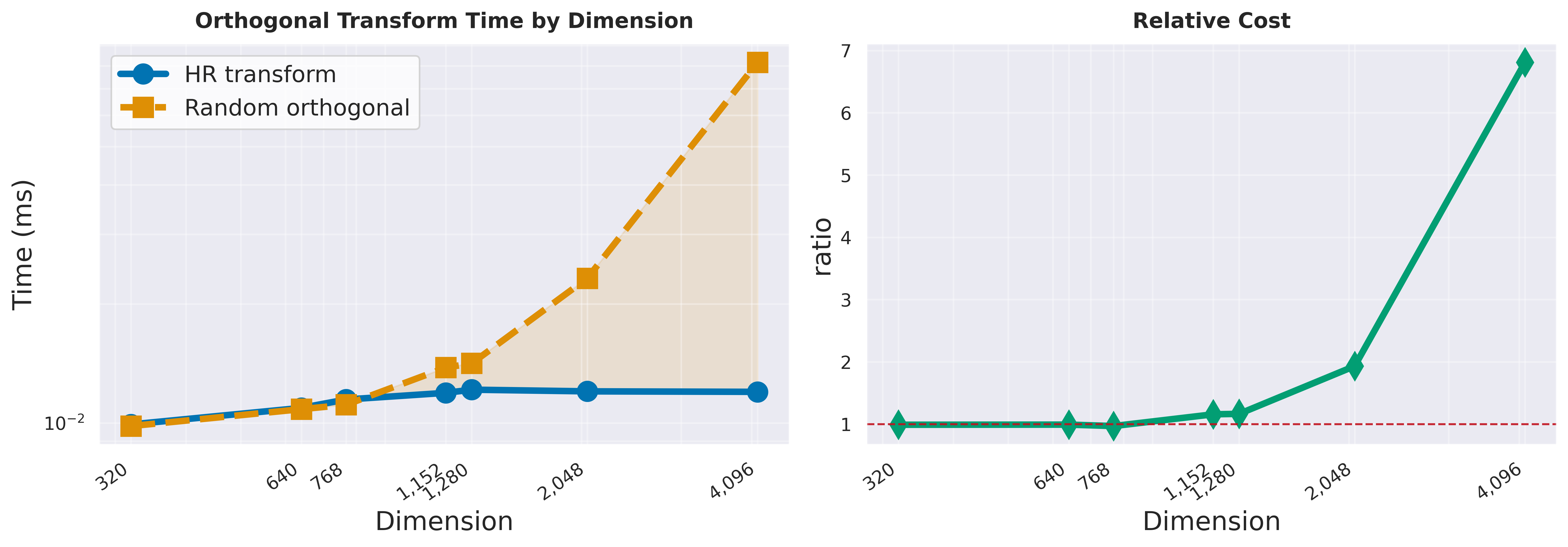}
    \caption{Time taken for HR vs random orthogonal transformation on the left and their relative cost on the right. }
    \label{fig: hr vs rand time}
\end{figure}

In this experiment, we compare HR vs Random Orthogonal transform in terms of computational cost. We measure the time for the common attention dimensions found in Stable Diffusion v1.5 and DiT models. All the times are measured on an NVIDIA-A100 machine. 
For a random orthogonal transform, we need $\mathcal{O}(d^2)$ computations while HR only needs $\mathcal{O}(d \log d)$ owing to the efficient Kronecker structure of HR matrices. 
Figure \ref{fig: hr vs rand time} shows the time taken by the HR and random orthogonal transform and their relative cost (ratio of the two times). 
We can see that at very low dimensions, both the methods perform similarly, but as the dimension increases, HR performs much better than random orthogonal transform, almost $7\times$ faster, at a dimension of 4096.

\section{Experiment Details}
\label{sec: experiment details}
In this section, we provide additional details about the experiments that we omitted in the main text due to space constraints. We also provide additional images generated by the models. Note that we do not retrain the models again. We use the same models that were used in the main text and provide additional generated images.

\subsection{Subject-driven Generation}
The goal of the experiment is to learn new objects from only a few examples of the object shown to the model. To this end, we learn a unique identifier to anchor the object in the model's text space and fine-tune the attention matrices that feed this information into the generation pipeline. We use Stable Diffusion v1.5 \citep{rombach2022highresolutionimagesynthesislatent} as the pretrained network and evaluate STODA and other methods such as DreamBooth \citep{ruiz2022dreambooth}, LoRA \citep{hu2022lora}, and OFT \citep{qiu2024controllingtexttoimagediffusionorthogonal}.

\noindent \textbf{Dataset} We use the DreamBooth dataset \citep{ruiz2022dreambooth}, which contains a collection of 30 subjects that include unique objects and pets such as animal-themed backpacks, toys, animals, cartoons, etc. For evaluation, they have 25 prompts, which are divided as 20 recontextualization prompts (placing the object in different scenarios) and 5 property modification prompts (changing color, texture, etc.) for objects, and 10 recontextualization, 10 accessorization (changing outfit, accessories, etc.), and 5 property modification prompts for live subjects.

\noindent \textbf{Objective} We follow the loss function in Dreambooth \citep{ruiz2022dreambooth} --- diffusion reconstruction loss and the prior preservation loss. 
\begin{equation}
    \mathbb{E}_{x,c,\epsilon,\epsilon',t}[w_t || \hat{x}_\theta (\alpha_t x + \sigma_t \epsilon, c) ||_2^2 + \lambda w_{t'} || \hat{x}_\theta (\alpha_{t'} x_{pr} + \sigma_{t'} \epsilon', c_{pr}) - x_{pr} ||_2^2 ]
\end{equation}

\noindent \textbf{Metrics} We evaluate subject fidelity - which measures how well the fine-tuned model preserves the details in the subject, prompt fidelity - which describes how well the generated images match the description in the text prompt and generation diversity, which measures the variance in the generated images. For image fidelity, we use CLIP-I \citep{radford2021learning}, DINO \citep{caron2021emerging} scores which measure the average pairwise cosine similarity of CLIP and ViT S/16 DINO embeddings of the generated and real images, respectively. For text fidelity, we measure the CLIP-T \citep{radford2021learning} score, which is the average cosine similarity of the clip embeddings of the text prompt and the generated images. To evaluate the diversity in the generated images, we use LPIPS \citep{zhang2018unreasonable}, which calculates the cosine similarity between the generated images of a given subject for a given prompt. 

\subsection{Fine-Tuning for Different Styles}
\label{sec:style tuning appendix}

\textbf{Dataset} In this experiment, we fine-tune Text-to-Image models on five widely used datasets for fine-tuning on CIVITAI \citep{mnemic2024lora}, namely BarbieCore, Cyberpunk, ElementFire, Expedition, and Hornify. 
Table \ref{tab: style dataset sizes} shows the size of these datasets.
Here, the goal is to learn new styles from the downstream dataset.
We use models that are available on the Hugging Face hub that are designed for consumer devices, specifically, Pixart-$\Sigma$ \citep{chen2024pixartsigma}, SANA \citep{xie2024sanaefficienthighresolutionimage}, and Nitro-T \citep{haridas2025nitrot}.

\noindent \textbf{Objective} To adapt the models to these specific aesthetic domains, we optimize the adapters by minimizing the discrepancy between the model predictions and ground-truth target. 
Pixart-$\Sigma$ is trained with the diffusion objective, so we minimize the loss function 
\begin{equation}\mathcal{L}_{style} = \mathbb{E}_{x, c, \epsilon, t} \left[ | \epsilon - \epsilon_\theta(z_t, t, c) |_2^2 \right]\end{equation}
where $z_t$ is the style-conditioned latent at timestep $t$, $\epsilon$ is the Gaussian noise added to the clean latent $x$, $c$ represents the style-specific text embedding, and $\epsilon_\theta$ denotes the predicted model. Conversely, SANA \citep{xie2024sanaefficienthighresolutionimage} and Nitro-T \citep{haridas2025nitrot} were trained with the flow matching objective, so, we optimize the adapters for these models by minimizing the error between predicted and ground-truth vector field (velocity):
\begin{equation}
\mathcal{L}_{style} = \mathbb{E}_{x, c, \epsilon, t} \left[ \| (x - \epsilon) - v_\theta(z_t, t, c) \|_2^2 \right]
\end{equation}
where $v_\theta$ is the velocity predicted by the flow model.

\textbf{Hyperparameters} Across all three backbones reported in the paper, we adapt all the attention projections. We use the AdamW optimizer with a weight decay of $1e-2$ and a constant learning rate scheduler. We pick the learning rate for STODA between $\{1e-4, 1e-3\}$, and the baselines get the best learning rate between $5e-5$ and $3e-4$. We use a batch size of 16 for all the experiments. We train for 2000 optimizer steps with gradient clipping applied with an $\ell_2$ norm of $1$.

\textbf{Metrics} We fine-tune all the attention matrices with different methods and measure the CLIP score and FID of the generated images and the images in the training set. 

\begin{figure}[tb!]
    \centering
    \includegraphics[width=0.96\textwidth]{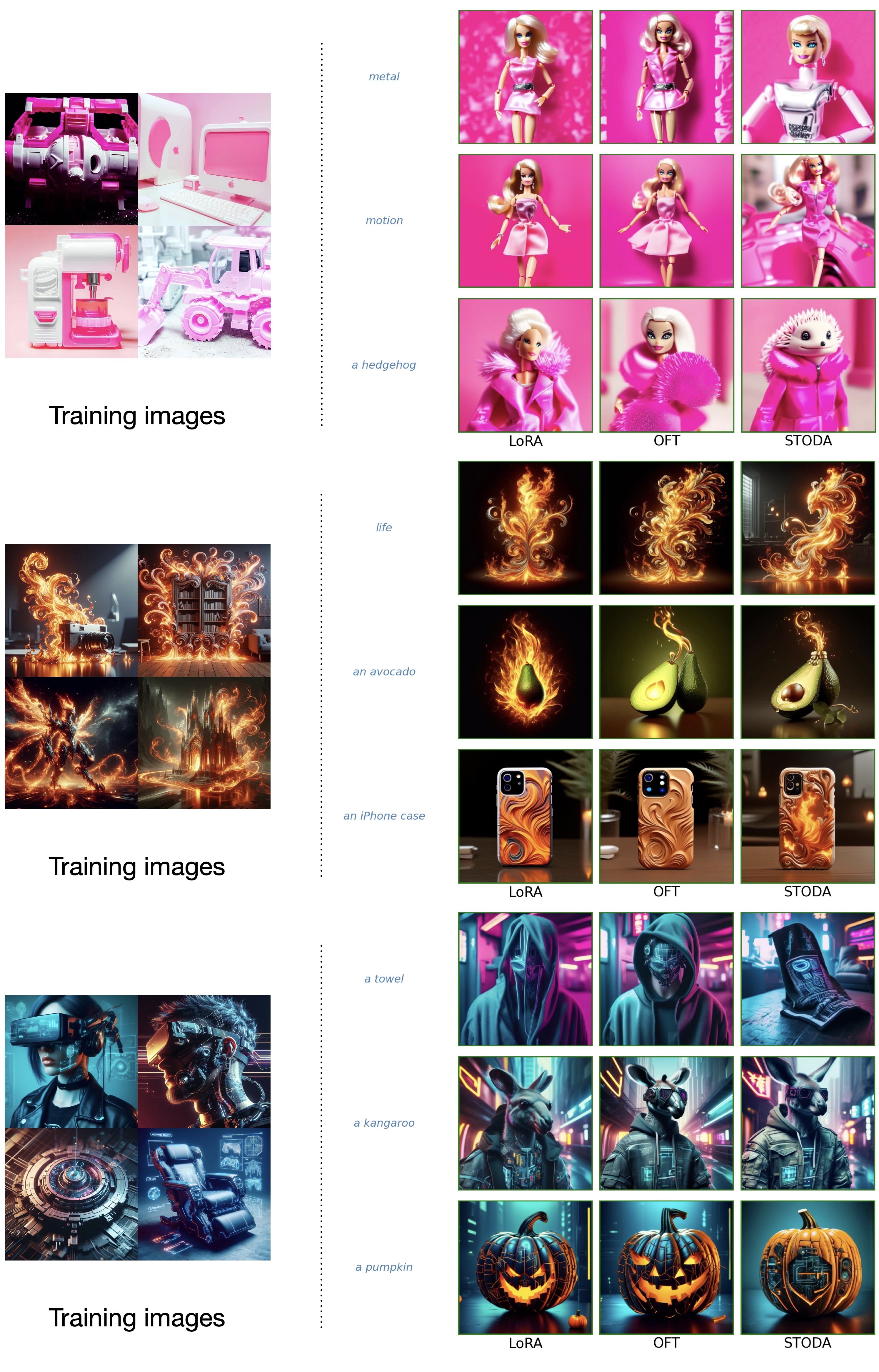}
    \caption{Example images generated by different methods for style-based generation.}
    \label{fig:sara123}
\end{figure}

\begin{figure}[tb!]
    \centering
    \includegraphics[width=0.96\textwidth]{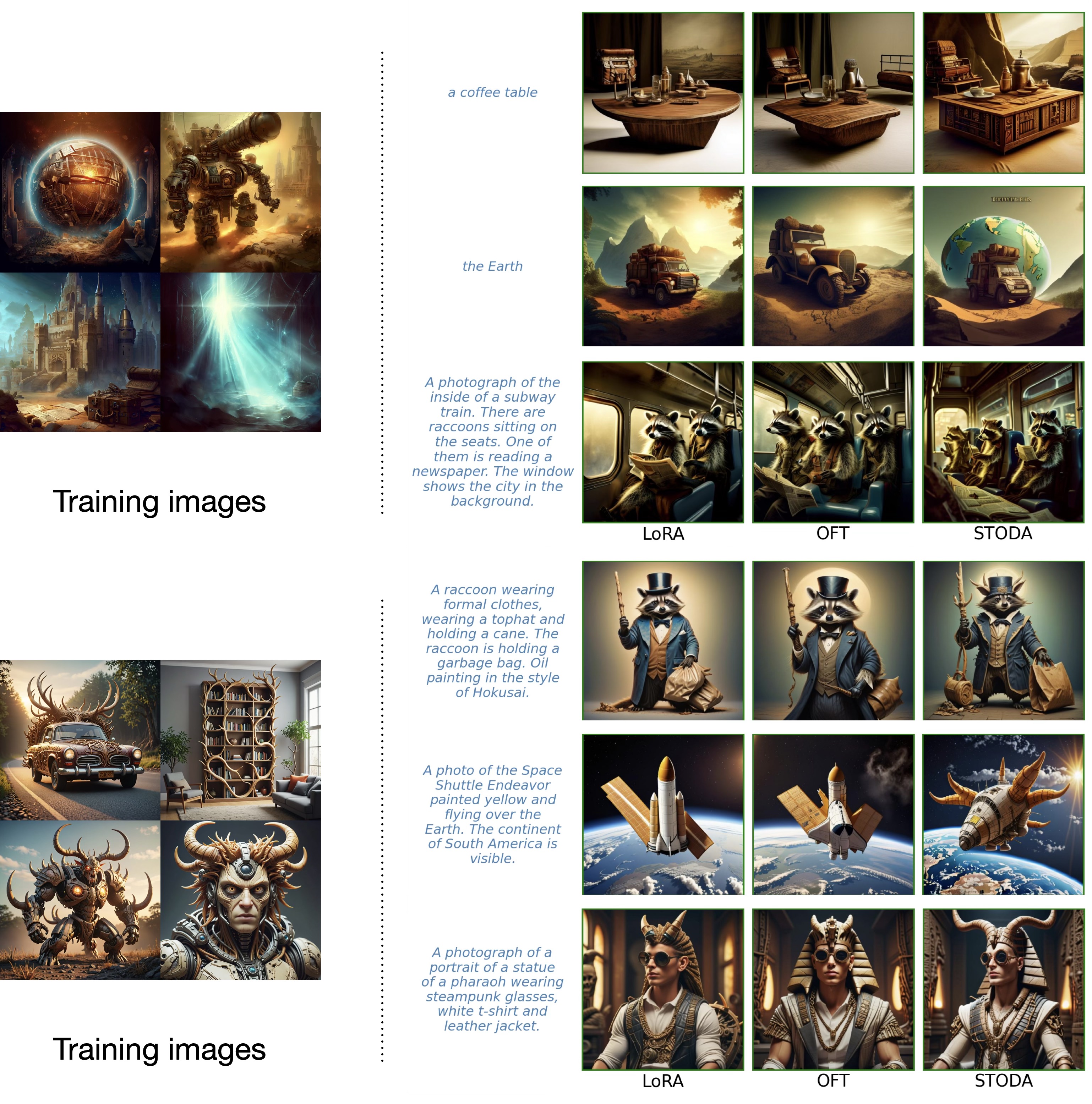}
    \caption{Additional images for the style-based generation experiment.}
    \label{fig:sara45}
\end{figure}

Figure \ref{fig:sara123}, Figure \ref{fig:sara45} show additional generated images with different styles.

\subsection{Direct Preference Optimization}
In this experiment, we fine-tune the Pixart-$\Sigma$ model \citep{chen2024pixartsigma} to align with human preferences using Diffusion-DPO \citep{wallace2023diffusionmodelalignmentusing}. 

\noindent \textbf{Dataset} We use the Pick-a-Pic dataset \citep{kirstain2023pickapic}, which contains text-to-image prompts paired with human preference judgments.
This dataset provides bias towards vivid aesthetics, clear compositions, and prompt adherence, providing guidance for human preference alignment.

\noindent \textbf{Objective} We use the Diffusion-DPO objective \citep{wallace2023diffusionmodelalignmentusing} to align the model with the Pick-a-Pic dataset. Diffusion-DPO reformulates the standard DPO objective for continuous diffusion models, directly updating the policy to maximize the likelihood of the chosen image $x_w$ and minimize the likelihood of the rejected image $x_l$.
\begin{equation}
\mathcal{L}_{DPO} = \mathbb{E}_{t, \epsilon, (x_w, x_l), c} \left[ - \log \sigma \left( \beta \left( \| \epsilon - \epsilon_\theta(z_t^{(l)}, t, c) \|_2^2 - \| \epsilon - \epsilon_\theta(z_t^{(w)}, t, c) \|_2^2 \right) \right) \right]
\label{eqn:diffusion dpo objective}
\end{equation}
where $z_t^{(w)}$ and $z_t^{(l)}$ are the noisy latents for the chosen and rejected images respectively, and $\beta$ controls the strength of the reference model divergence penalty. We freeze the backbone model and add adapters to all the attention matrices and train them with the Diffusion-DPO objective.
We use similar hyperparameters as the style transfer experiment.

\section{Limitations}
\label{sec: limitations}

\textbf{The anti-collapse theorem is stated for linear cores.} Thm.~\ref{thm:anti_collapse} and Prop.~\ref{prop:pairwise_sep} characterize collapse for linear cores, which covers the tensor-train cores used in all our fine-tuning experiments. Prop.~\ref{prop:pairwise_sep} relies on the low bond dimension of the core and is vacuous for unconstrained cores. For general nonlinear cores (used only in \S\ref{sec: Applying STODA to Diffusion Pre-Training}), the theorem applies only locally, to the core Jacobians, and we do not have a global result.

\textbf{Cross-term suppression is exact only in a special case.} Prop.~\ref{prop:cross_term}(iii)
assumes identical core perturbations $\Delta_i=\Delta_j$. For independently learned cores, small cross-terms rest on the assumption that the learned perturbations are roughly balanced between the two eigenspaces of $\mathcal{C}_{P_{ij}}$, which we support with measurements (\S\ref{sec: cross-term measurements}) but do not prove.

\textbf{The expert count is bounded by the dimension.} $\rho(d)-1$ limits the number of
non-redundant views a layer can host. We use this as a design principle, but it also means the
pool is limited for small or odd $d$, where we fall back to zero-padding
(\S\ref{sec: Hardware-Aligned Dimensionality and Arbitrary Dimensions}).